\documentclass[11pt]{article}

\usepackage[preprint]{acl}

\usepackage{times}
\usepackage{latexsym}

\usepackage[T1]{fontenc}

\usepackage[utf8]{inputenc}

\usepackage{microtype}

\usepackage{inconsolata}

\usepackage{graphicx}
\usepackage{enumitem}
\usepackage{amsmath}
\usepackage{amssymb}
\usepackage{booktabs} 
\usepackage{multirow}
\usepackage[table]{xcolor}
\usepackage{array}
\usepackage{tikz}
\usepackage{tabularx}

\definecolor{barGray}{HTML}{A3B0BA}
\definecolor{barTeal}{HTML}{0E6E73}
\definecolor{barCharcoal}{HTML}{5A6570}
\definecolor{barAxis}{HTML}{94A2B0}
\definecolor{rowFR}{HTML}{EEF6F6}

\newcommand{\dbaraxis}{%
  \begin{tikzpicture}[baseline=2.0pt, x=0.28cm, y=1pt]
    \useasboundingbox (-1.12,0.5) rectangle (3.34,6.8);
    \draw[barAxis, line width=0.50pt] (-1.0,0.6) -- (3.0,0.6);
    \draw[barAxis, line width=0.50pt] (-1.0,0.6) -- (-1.0,2.1);
    \draw[barAxis, line width=0.65pt] (0.0,0.6) -- (0.0,2.4);
    \draw[barAxis, line width=0.50pt] (3.0,0.6) -- (3.0,2.1);
    \node[font=\tiny, text=black!65, anchor=south, inner sep=0.6pt] at (-1.0,2.3) {$-$1};
    \node[font=\tiny, text=black!80, anchor=south, inner sep=0.6pt] at (0.0,2.3) {0};
    \node[font=\tiny, text=black!65, anchor=south, inner sep=0.6pt] at (3.0,2.3) {$+$3};
  \end{tikzpicture}%
}

\newcommand{\dbar}[2]{%
  \begin{tikzpicture}[baseline=0pt, x=0.28cm, y=1pt]
    \useasboundingbox (-1.12,0) rectangle (3.34,6.6);
    \draw[overlay, barAxis, line width=0.50pt] (0,-2.3) -- (0,8.7);
    \ifdim #2pt=0pt\else\fill[#1, rounded corners=0.7pt] (0,0.9) rectangle (#2,5.7);\fi
  \end{tikzpicture}%
}
\newcommand{\dbarTop}[2]{%
  \begin{tikzpicture}[baseline=0pt, x=0.28cm, y=1pt]
    \useasboundingbox (-1.12,0) rectangle (3.34,6.6);
    \draw[overlay, barAxis, line width=0.50pt] (0,-2.3) -- (0,7.2);
    \ifdim #2pt=0pt\else\fill[#1, rounded corners=0.7pt] (0,0.9) rectangle (#2,5.7);\fi
  \end{tikzpicture}%
}
\newcommand{\dbarBot}[2]{%
  \begin{tikzpicture}[baseline=0pt, x=0.28cm, y=1pt]
    \useasboundingbox (-1.12,0) rectangle (3.34,6.6);
    \draw[overlay, barAxis, line width=0.50pt] (0,-0.8) -- (0,8.7);
    \ifdim #2pt=0pt\else\fill[#1, rounded corners=0.7pt] (0,0.9) rectangle (#2,5.7);\fi
  \end{tikzpicture}%
}
\newcommand{\dbarRef}{%
  \begin{tikzpicture}[baseline=0pt, x=0.28cm, y=1pt]
    \useasboundingbox (-1.12,0) rectangle (3.34,6.6);
    \node[font=\tiny\itshape, text=black!45, anchor=base] at (1.0,1.0) {100\% ref.};
  \end{tikzpicture}%
}

\newcommand{\dbaraxisFPR}{%
  \begin{tikzpicture}[baseline=2.0pt, x=0.56cm, y=1pt]
    \useasboundingbox (-1.22,0.5) rectangle (1.86,6.8);
    \draw[barAxis, line width=0.55pt] (-1.0,0.6) -- (1.5,0.6);
    \draw[barAxis, line width=0.55pt] (-1.0,0.6) -- (-1.0,2.2);
    \draw[barAxis, line width=0.45pt] (-0.5,0.6) -- (-0.5,1.5);
    \draw[barAxis, line width=0.70pt] (0.0,0.6) -- (0.0,2.5);
    \draw[barAxis, line width=0.45pt] (0.5,0.6) -- (0.5,1.5);
    \draw[barAxis, line width=0.45pt] (1.0,0.6) -- (1.0,1.5);
    \draw[barAxis, line width=0.55pt] (1.5,0.6) -- (1.5,2.2);
    \node[font=\tiny, text=black!70, anchor=south, inner sep=0.6pt] at (-1.0,2.3) {$-$1};
    \node[font=\tiny, text=black!85, anchor=south, inner sep=0.6pt] at (0.0,2.3) {0};
    \node[font=\tiny, text=black!70, anchor=south, inner sep=0.6pt] at (1.5,2.3) {$+$1.5};
  \end{tikzpicture}%
}
\newcommand{\dbarFPR}[2]{%
  \begin{tikzpicture}[baseline=0pt, x=0.56cm, y=1pt]
    \useasboundingbox (-1.22,0) rectangle (1.86,6.6);
    \draw[overlay, barAxis, line width=0.55pt] (0,-2.3) -- (0,8.7);
    \ifdim #2pt=0pt\else
      \pgfmathsetmacro{\frrad}{abs(#2)<0.09 ? 0.25 : 0.70}%
      \fill[#1, rounded corners=\frrad pt] (0,0.9) rectangle (#2,5.7);
    \fi
  \end{tikzpicture}%
}
\newcommand{\dbarTopFPR}[2]{%
  \begin{tikzpicture}[baseline=0pt, x=0.56cm, y=1pt]
    \useasboundingbox (-1.22,0) rectangle (1.86,6.6);
    \draw[overlay, barAxis, line width=0.55pt] (0,-2.3) -- (0,7.2);
    \ifdim #2pt=0pt\else
      \pgfmathsetmacro{\frrad}{abs(#2)<0.09 ? 0.25 : 0.70}%
      \fill[#1, rounded corners=\frrad pt] (0,0.9) rectangle (#2,5.7);
    \fi
  \end{tikzpicture}%
}
\newcommand{\dbarBotFPR}[2]{%
  \begin{tikzpicture}[baseline=0pt, x=0.56cm, y=1pt]
    \useasboundingbox (-1.22,0) rectangle (1.86,6.6);
    \draw[overlay, barAxis, line width=0.55pt] (0,-0.8) -- (0,8.7);
    \ifdim #2pt=0pt\else
      \pgfmathsetmacro{\frrad}{abs(#2)<0.09 ? 0.25 : 0.70}%
      \fill[#1, rounded corners=\frrad pt] (0,0.9) rectangle (#2,5.7);
    \fi
  \end{tikzpicture}%
}
\newcommand{\dbarRefFPR}{%
  \begin{tikzpicture}[baseline=0pt, x=0.56cm, y=1pt]
    \useasboundingbox (-1.22,0) rectangle (1.86,6.6);
    \node[font=\tiny\itshape, text=black!45, anchor=base] at (0.30,1.0) {100\% ref.};
  \end{tikzpicture}%
}

\title{You Cannot Distill What You Cannot See: Fast Pre-LLM Visual Token Routing for Multimodal LLMs}

\author{%
  \normalfont\large
  Xinqing Li\textsuperscript{1},
  Shuhao Kang\textsuperscript{1},
  Tianzhi Zhu\textsuperscript{1}, \\
  \normalfont\large
  Le Zhang\textsuperscript{2},
  Ming-Ming Cheng\textsuperscript{1,3,4},
  Yun Liu\textsuperscript{1,3,4,}\thanks{Corresponding author.}
  \\[3pt]
  \normalfont\normalsize
  \textsuperscript{1}\,VCIP, College of Computer Science, Nankai University \\
  \normalfont\normalsize
  \textsuperscript{2}\,College of Computer Science and Software Engineering, Hohai University \\
  \normalfont\normalsize
  \textsuperscript{3}\,Academy for Advanced Interdisciplinary Studies, Nankai University \\
  \normalfont\normalsize
  \textsuperscript{4}\,Nankai International Advanced Research Institute, Shenzhen Futian%
}

\begin{document}
\setcounter{footnote}{1}
\maketitle
\begin{abstract}
Visual token pruning reduces prefill cost in multimodal large language models yet often impairs fine-grained reading. Our controlled diagnostics identify the loss of visual evidence during pruning as a major bottleneck. In output-level on-policy distillation, full-view supervision improves reading accuracy over same-view supervision but increases object hallucinations when the student's pruned input is held fixed. We introduce \textbf{ForeRoute}, a lightweight pre-LLM router that shifts full-view supervision upstream to visual token selection. With the backbone frozen, we train the router offline by distilling middle-layer attention from questions and reference answers, eliminating the need for online rollouts. At inference, given only the image and question, the router fuses predicted relevance with visual saliency for parallel top-$K$ selection and local merging. Across three MLLMs at 35\% retention, ForeRoute retains 96.5\%--98.8\% of unpruned VQA performance, outperforming other pre-LLM pruners on average and data-matched output distillation on reading tasks. On a single RTX 4090, median compression time remains below 12.9\,ms on benchmark inputs, and ForeRoute achieves up to a $3.54\times$ speedup in time to first token at 20\% retention. Source code will be released.
\end{abstract}

\section{Introduction}
\label{sec:intro}
Multimodal large language models (MLLMs) encode high-resolution images into long sequences of visual tokens~\citep{bai2025qwen3,li2025llavaonevision}, increasing prefill latency and the memory required for the key--value (KV) cache. Visual token pruning reduces both costs~\citep{chen2024image}, particularly when applied before the language model (pre-LLM) to shorten the visual sequence across all decoder layers~\citep{yang2025visionzip,alvar2025divprune}. However, aggressive pruning can impair fine-grained reading. For example, the answer to a question about a chart or document may depend on a single label or table entry~\citep{masry2022chartqa,mathew2021docvqa}. This raises a central question: \emph{does the drop in reading accuracy after pruning stem primarily from insufficient use of the retained tokens or from the loss of critical visual evidence?}

\begin{figure*}[!t]
    \centering
    \includegraphics[width=.99\textwidth]{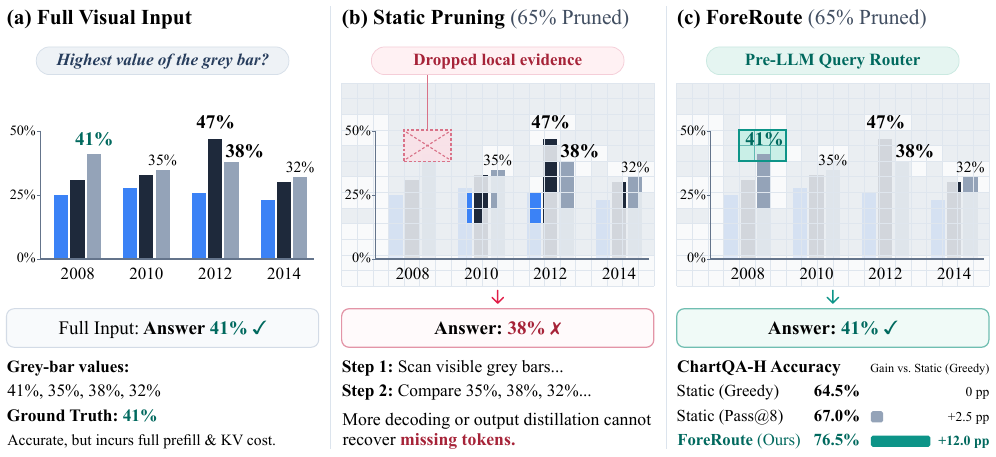}
    \caption{\textbf{Pre-LLM visual routing at 35\% retention.} In this illustration, static pruning (b) drops the 41\% label in (a), while ForeRoute (c) retains it. We report Qwen3-VL-4B accuracy on 200 ChartQA-H questions (bottom right).}    
    \label{fig1:diagram}
\end{figure*}

We probe both explanations on 200 ChartQA questions with annotated answer regions~\citep{masry2022chartqa}. At 35\% retention, we sample multiple answers for each pruned input~\citep{jeddi2026scopd}. Pass@8 exceeds greedy accuracy by only 2.5 percentage points. At the same token budget, replacing a small fraction of retained tokens with discarded tokens from the answer regions improves greedy accuracy by 18.0 points over matched random replacement. This contrast points to missing visual evidence as a major bottleneck in chart reading (Figure~\ref{fig1:diagram}(a--b)). Even without region annotations, middle-layer question-to-image attention from the unpruned model can help identify tokens to restore.

Recent work on visual pruning uses output-level on-policy distillation (OPD)~\citep{agarwal2024policy}. The unpruned model supervises responses that the student generates from the retained tokens~\citep{jeddi2026scopd,li2026fewer}. We hold the student's input fixed and give the teacher either the same pruned view or the full image. Compared with the same-view teacher, the full-view teacher improves ChartQA accuracy but increases false positives on POPE~\citep{li2023evaluating} and object hallucinations in captions~\citep{rohrbach2018object}. These findings motivate shifting full-view supervision upstream, from output generation to visual token selection.

A router must select visual tokens before the answer is known. MAP~\citep{sun2026learning} predicts which visual tokens the teacher attends to as it reads the question. During training, we can also observe its attention while it reads the reference answer. In Figure~\ref{fig1:diagram}, the question calls for comparing all four grey bars, while the answer singles out the 41\% label. Can a router trained on both signals retain such evidence from the image and question alone? We also aim to select the most relevant tokens in parallel because MAP's sequential selection can offset prefill savings on high-resolution images.

We propose \textbf{ForeRoute}, a lightweight pre-LLM router (Figure~\ref{fig1:diagram}(c)). We combine question and answer attention from the teacher's middle layers into a single target distribution over visual tokens. With the backbone frozen, we train the router offline to predict this distribution from the image and question alone. At inference, ForeRoute fuses predicted relevance with visual saliency for parallel top-$K$ selection and merges visually similar neighbors into the retained tokens. We make three contributions:
\begin{itemize}[leftmargin=*, topsep=0pt, itemsep=2pt, parsep=0pt]
    \item We identify visual evidence loss as a major bottleneck in chart reading and document an accuracy--faithfulness trade-off when comparing full-view and same-view OPD on fixed pruned inputs.
    \item We introduce \textbf{ForeRoute}, a lightweight router for parallel pre-LLM token selection. We train one router per backbone via answer-conditioned attention distillation. The token budget can then be adjusted at inference without retraining.
    \item Across three MLLMs, ForeRoute outperforms other pre-LLM pruners and data-matched OPD in average VQA performance, with up to a $3.54\times$ speedup in time to first token (TTFT).
\end{itemize}

\section{Related Work}
\label{sec:related}
\subsection{Visual Token Compression}
\label{subsec:related_visual}
The speedup from visual token pruning depends in part on where pruning occurs. In-LLM methods~\citep{chen2024image,zhang2025sparsevlm} reduce computation in subsequent decoder layers, while pre-LLM pruning~\citep{li2026beyond} shortens the visual sequence across all decoder layers. Among query-agnostic pre-LLM methods, VisionZip~\citep{yang2025visionzip} combines visual saliency with token merging, while DivPrune~\citep{alvar2025divprune} favors feature diversity. CDPruner~\citep{zhang2025beyond} incorporates instruction relevance into its diversity criterion, whereas LearnPruner~\citep{takezoe2026learnpruner} combines pre-LLM compression with question-guided pruning of visual tokens at an intermediate decoder layer.
 
MAP~\citep{sun2026learning} distills middle-layer question-to-image attention into a pre-LLM predictor that guides sequential token selection. Concurrent work uses answers to guide token pruning and region localization. DiFiT~\citep{zhang2026difit} trains a selector on reference answers and full-view predictions by backpropagating through the frozen LLM, while Ansight~\citep{gholami2027ansight} distills gradient-based attributions for generated answers. LookZoom~\citep{hu2026zoom} uses answer attention to predict which region to magnify. ForeRoute jointly distills question and reference-answer attention into a lightweight router without backpropagating through the LLM. At inference, it selects the top-$K$ visual tokens in parallel before prefill.

\begin{table*}[!t]
    \centering
    \small
    \setlength{\tabcolsep}{3pt}
    \begin{minipage}[t]{0.49\textwidth}
        \centering
        \textbf{(a) Sampling and Token Replacement}\par
        \vspace{2pt}
        \begin{tabular*}{\linewidth}{@{\extracolsep{\fill}}lrrr@{}}
            \toprule
            \multirow{2}{*}{Method} & \multicolumn{2}{c}{ChartQA-H (\%)} & \multirow{2}{*}{$\Delta$ [95\% CI]} \\
            \cmidrule(lr){2-3}
            & Score & Control & \\
            \midrule
            Dense (100\%) & 88.5 & -- & -- \\
            \midrule
            \multicolumn{4}{@{}l}{\textit{Fixed pruned input}} \\
            Pass@8 & 67.0 & Greedy (64.5) & +2.5 [0.5, 4.9] \\
            \midrule
            \multicolumn{4}{@{}l}{\textit{Token replacement at a fixed budget}} \\
            Oracle & 82.5 & Random (64.5) & +18.0 [12.4, 23.9] \\
            Teacher & 69.5 & Random (64.0) & +5.5 [1.0, 10.1] \\
            \bottomrule
        \end{tabular*}
    \end{minipage}
    \hfill
    \begin{minipage}[t]{0.48\textwidth}
        \centering
        \textbf{(b) Accuracy and Faithfulness under OPD}\par
        \vspace{2pt}
        \begin{tabular*}{\linewidth}{@{\extracolsep{\fill}}lrrrr@{}}
            \toprule
            \multirow{2}{*}{Method} & \multirow{2}{*}{ChartQA $\uparrow$} & \multicolumn{2}{c}{POPE} & \multirow{2}{*}{CHAIR-i $\downarrow$} \\
            \cmidrule(lr){3-4}
            & & Recall $\uparrow$ & FPR $\downarrow$ & \\
            \midrule
            Undistilled & 71.12 & 81.64 & 4.87 & 9.82 \\
            \midrule
            SCOPD & 73.00 & 84.51 & 6.42 & 10.08 \\
            SCOPD+ & 73.92 & 84.40 & 6.44 & 11.63 \\
            \midrule
            \multicolumn{5}{@{}l}{\textit{Teacher view (identical textual cues)}} \\
            Same-view & 68.84 & 81.18 & 4.47 & 9.70 \\
            Full-view & 72.80 & 83.67 & 6.00 & 20.44 \\
            \bottomrule
        \end{tabular*}
    \end{minipage}
    \caption{\textbf{Diagnostics on Qwen3-VL-4B at 35\% retention.} (a) Paired gains (pp) on 200 ChartQA-H questions with 95\% bootstrap CIs. (b) Scores (\%) on the full ChartQA test set, POPE, and CHAIR after OPD on 2,000 examples.}
    \label{tab:diagnosis}
\end{table*}

\subsection{Output-Level Distillation}
\label{subsec:related_distillation}
Distillation helps preserve accuracy after compression~\citep{wen2025efficient,zhang2026shortopd}. OPD supervises student-generated responses~\citep{agarwal2024policy,gu2024minillm}. In unpruned MLLMs, crops or masks can refine teacher supervision~\citep{yuan2026vision,bi2026opd,zhang2026vad}.

Under visual pruning, \citet{jeddi2026scopd} show that repeated sampling from the same pruned input can recover answers missed by greedy decoding. Their method, SCOPD, uses a full-view teacher to help the student exploit the retained evidence. SCOPD+ targets response positions most sensitive to the visual token budget, while LT-OPD~\citep{li2026fewer} gradually reduces the student's budget during training. All three methods use full-view supervision to guide next-token prediction, whereas ForeRoute uses it to guide visual token selection.

\section{Diagnosing Visual Evidence Loss}
\label{sec:diagnosis}
Does pruning discard evidence needed for fine-grained reading, and can output distillation compensate for this loss? We study both questions on Qwen3-VL-4B at 35\% retention with Undistilled as our static pre-LLM pruning baseline (Table~\ref{tab:diagnosis}).

\noindent\textbf{Evidence Loss vs.\ Underutilization.}
On the 200 ChartQA-H questions, pruning turns 54 correct answers into errors under greedy decoding. With the pruned input fixed, eight samples yield at least one correct answer for only 5 of these questions (Pass@8). At the same token budget, restoring discarded tokens from the answer region (Oracle) corrects 37 of the 54 errors under greedy decoding, compared with 2 for matched random replacement.

Across all 200 questions, Oracle closes 75\% of the accuracy gap to Dense (Table~\ref{tab:diagnosis}(a)), pointing to missing visual evidence as a major bottleneck in chart reading. Even without answer-region annotations, the unpruned model's middle-layer question-to-image attention can guide token replacement (Teacher). This yields 69.5\% greedy accuracy, 5.5~pp above its matched random control.

\noindent\textbf{Limits of Output Distillation.}
We train each OPD variant on 2,000 examples with the student's pruned input held fixed (Table~\ref{tab:diagnosis}(b)). Compared with Undistilled, SCOPD and SCOPD+ improve accuracy on the full ChartQA test set but increase the false positive rate (FPR) on POPE.

In a separate comparison, we give both teachers identical textual cues and vary only which visual tokens they see. With same-view supervision, ChartQA accuracy falls below that of Undistilled. Switching to full-view supervision raises ChartQA accuracy from 68.84\% to 72.80\% and improves POPE recall. It also raises the POPE FPR by 1.53~pp and \mbox{CHAIR-i} by 10.74~pp (Appendix~\ref{app:opd_audit}).

This trade-off and the gains from token replacement motivate using full-view attention to guide token selection. We ask whether attention from reference answers can complement question attention when training a lightweight pre-LLM visual router.

\begin{figure*}[!t]
    \centering
    \includegraphics[width=\textwidth]{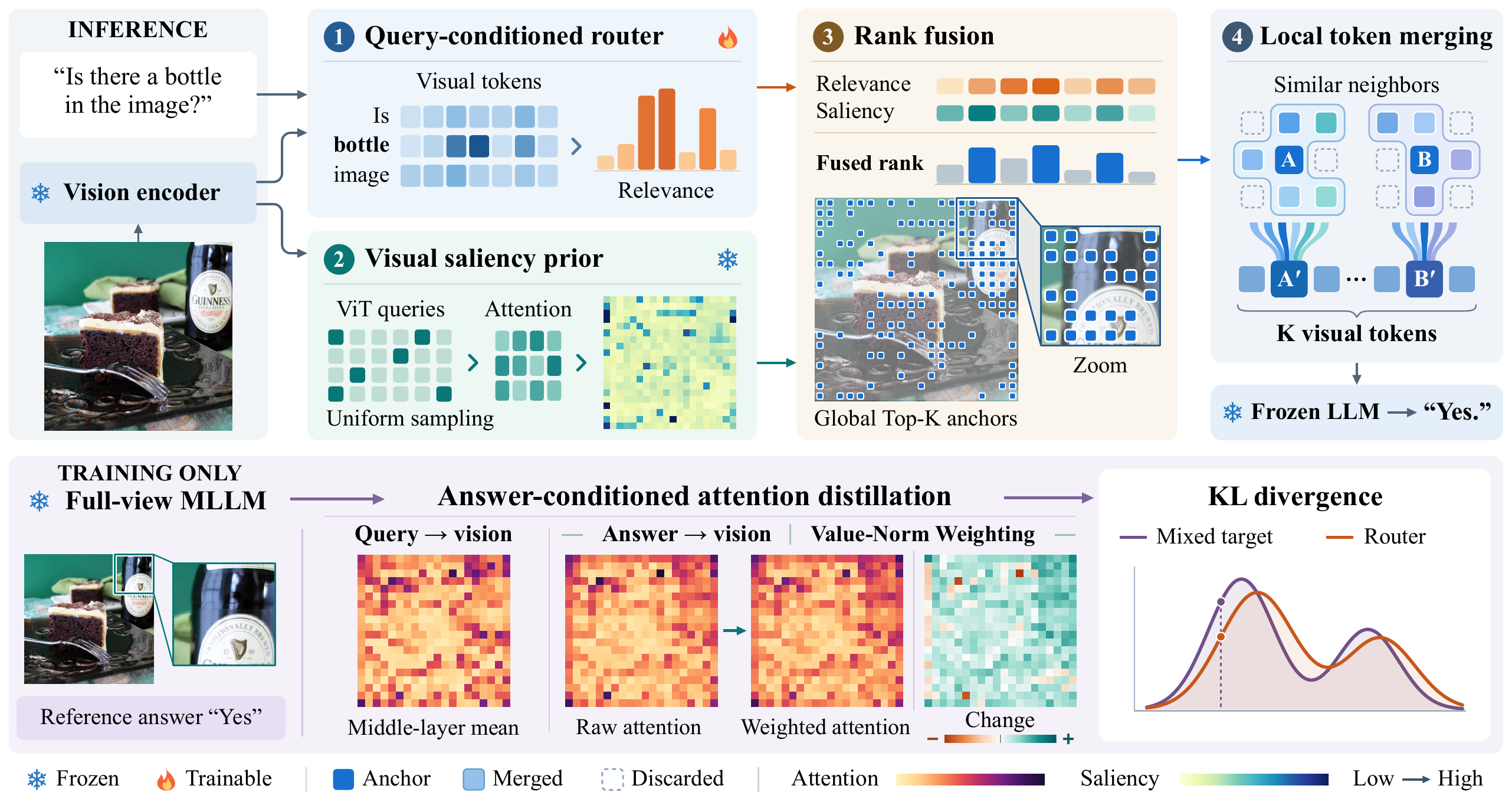}
    \caption{\textbf{Overview of ForeRoute.} At inference, ForeRoute fuses relevance and saliency for parallel selection and local merging. The router learns from a frozen teacher's question and answer attention without seeing the answer.}
    \label{fig2:framework}
\end{figure*}

\section{Method}
\label{sec:method}
As shown in Figure~\ref{fig2:framework}, ForeRoute distills question and answer attention into a lightweight pre-LLM router. At inference, it compresses $N$ visual tokens to $K$ using only the image and question.

\subsection{Answer-Conditioned Attention Distillation}
\label{subsec:distillation}
\noindent\textbf{Teacher Supervision.}
We use reference answers only to construct training targets for the router. Given all $N$ visual tokens, the frozen teacher reads the question followed by the reference answer. We extract two attention maps over visual tokens, one from question positions and the other from answer positions. Causal masking ensures that the reference answer cannot influence question attention.

Let $\mathcal{Q}$ denote evenly spaced positions in the question and $\mathcal{Y}$ all positions in the answer. We sum over heads $h$ and middle layers $\ell\in\mathcal{L}_{\mathrm{mid}}$ to obtain
\begin{equation}
\begin{aligned}
    \bar{A}^{\mathrm{q}}_i &= \frac{1}{|\mathcal{Q}|}\sum_{\ell,h}\sum_{m\in\mathcal{Q}} A^{(\ell,h)}_{mi}, \\
    \bar{A}^{\mathrm{a}}_i &= \frac{1}{|\mathcal{Y}|}\sum_{\ell,h}\sum_{n\in\mathcal{Y}} A^{(\ell,h)}_{ni}\bigl\lVert V^{(\ell,h)}_i\bigr\rVert_2,
\end{aligned}
\end{equation}
where $A^{(\ell,h)}_{mi}$ is the attention weight from text position $m$ to visual token $i$, and $V^{(\ell,h)}_i$ is the corresponding value vector. The question map aggregates attention weights directly, while the answer map aggregates the norms of attention-weighted value vectors. We normalize the two maps separately over visual tokens to obtain $t^{\mathrm{q}}$ and $t^{\mathrm{a}}$. With an answer weight $\lambda\in[0,1]$, the training target is
\begin{equation}
    t_i = (1-\lambda)\,t^{\mathrm{q}}_i + \lambda\,t^{\mathrm{a}}_i.
    \label{eq:teacher_target}
\end{equation}

\noindent\textbf{Router Prediction.}
The router learns to predict $t$ from the image and question alone. Separate linear projections and residual bottlenecks map question and visual embeddings to queries $q_{hm}$ and keys $k_{hi}$ in $\mathbb{R}^{d_h}$ for each of $H$ heads. For each sampled question token, a softmax with temperature $\tau$ converts the scaled query--key dot products into a distribution over the $N$ visual tokens. Each head pools these distributions using learned weights $g_{hm}$ normalized by a softmax over $\mathcal{Q}$. Averaging across heads gives the predicted relevance distribution
\begin{equation}
    p_i = \frac{1}{H}\sum_{h=1}^{H}\sum_{m\in\mathcal{Q}}
    g_{hm}\operatorname{softmax}_i\!\left(\frac{q_{hm}^{\top} k_{hi}}{\tau\sqrt{d_h}}\right).
\end{equation}

\noindent\textbf{Offline Training.}
Using cached embeddings and teacher targets, we train only the router to minimize $\mathcal{L}=D_{\mathrm{KL}}(t\|p)$. This requires no online rollouts or backpropagation through the frozen MLLM. Since the loss is independent of $K$, we train one router per backbone and reuse it across retention budgets.

\begin{table*}[!t]
    \centering
    \small
    \renewcommand{\arraystretch}{1.02}
    \setlength{\tabcolsep}{2.0pt}
    \begin{tabularx}{\textwidth}{>{\cellcolor{white}}c@{\hspace{5pt}}Xrrrrrrp{2pt}rl>{\hspace{4pt}}rl@{}}
        \cmidrule[\heavyrulewidth]{1-8}\cmidrule[\heavyrulewidth]{10-13}
        & \multirow{2}{*}{Method} & ChartQA & DocVQA-H & Hallusion & POPE & Rel. & CHAIR & & \multicolumn{2}{l}{POPE Recall$\uparrow$} & \multicolumn{2}{>{\hspace{4pt}}l@{}}{POPE FPR$\downarrow$} \\
        & & Acc.$\uparrow$ & ANLS$\uparrow$ & Acc.$\uparrow$ & F1$\uparrow$ & (\%)$\uparrow$ & CHAIR-i$\downarrow$ & & \multicolumn{1}{r}{\tiny\color{black!55}$\Delta$\,(pp)} & \dbaraxis & \multicolumn{1}{>{\hspace{4pt}}r}{\tiny\color{black!55}$\Delta$\,(pp)} & \dbaraxisFPR \\
        \cmidrule{1-8}\cmidrule{10-13}
        & \textcolor{black!55}{\textit{Dense (100\%)}} & \textcolor{black!55}{83.68} & \textcolor{black!55}{94.62} & \textcolor{black!55}{69.19} & \textcolor{black!55}{89.31} & \textcolor{black!55}{100.0} & \textcolor{black!55}{10.35} & & \textcolor{black!55}{84.60} & \dbarRef & \textcolor{black!55}{4.84} & \dbarRefFPR \\
        \addlinespace[1.5pt]
        & Undistilled & 71.12 & 72.04 & 64.88 & 87.55 & 88.2 & \underline{9.82} & & 81.64 & \dbarTop{barGray}{0.00} & 4.87 & \dbarTopFPR{barGray}{0.00} \\
        & SCOPD$^\dagger$ & \underline{74.08} & 80.51 & 65.51 & 88.19 & 91.8 & 11.95 & & 83.02 & \dbar{barGray}{1.38} & 5.27 & \dbarFPR{barGray}{0.40} \\
        & SCOPD+$^\dagger$ & 74.04 & 81.30 & 66.88 & \underline{88.62} & 92.6 & 12.21 & & 83.84 & \dbar{barGray}{2.20} & 5.38 & \dbarFPR{barGray}{0.51} \\
        & LT-OPD$^\dagger$ & 73.60 & 79.96 & 65.09 & 88.29 & 91.3 & 11.33 & & 83.07 & \dbar{barGray}{1.42} & 5.11 & \dbarFPR{barGray}{0.24} \\
        \addlinespace[1.5pt]
        & VisionZip & 71.40 & 84.18 & 67.19 & 87.79 & 92.4 & 10.03 & & 82.00 & \dbar{barGray}{0.36} & 4.80 & \dbarFPR{barGray}{-0.07} \\
        & DivPrune & 63.48 & 81.74 & 66.67 & 88.24 & 89.3 & 12.12 & & 83.13 & \dbar{barGray}{1.49} & 5.29 & \dbarFPR{barGray}{0.42} \\
        & MAP & 71.28 & \underline{86.17} & \textbf{69.19} & 87.67 & \underline{93.6} & 9.93 & & 81.13 & \dbar{barGray}{-0.51} & 3.96 & \dbarFPR{barGray}{-0.91} \\
        \rowcolor{rowFR}
        \multirow{-9}{*}[1pt]{\rotatebox[origin=c]{90}{\footnotesize\textbf{Qwen3-VL-4B}}}
        & \textbf{ForeRoute} & \textbf{77.08} & \textbf{90.04} & \underline{68.77} & \textbf{88.81} & \textbf{96.5} & \textbf{8.90} & \cellcolor{white} & 83.80 & \dbarBot{barTeal}{2.16} & 4.91 & \dbarBotFPR{barCharcoal}{0.04} \\
        \cmidrule{1-8}\cmidrule{10-13}
        & \textcolor{black!55}{\textit{Dense (100\%)}} & \textcolor{black!55}{85.08} & \textcolor{black!55}{95.02} & \textcolor{black!55}{73.92} & \textcolor{black!55}{88.44} & \textcolor{black!55}{100.0} & \textcolor{black!55}{9.86} & & \textcolor{black!55}{84.07} & \dbarRef & \textcolor{black!55}{6.04} & \dbarRefFPR \\
        \addlinespace[1.5pt]
        & Undistilled & 70.32 & 75.18 & 66.77 & 87.20 & 87.7 & 9.31 & & 81.42 & \dbarTop{barGray}{0.00} & 5.33 & \dbarTopFPR{barGray}{0.00} \\
        & SCOPD$^\dagger$ & 76.24 & 84.38 & 70.03 & \underline{88.16} & 93.2 & 9.41 & & 83.80 & \dbar{barGray}{2.38} & 6.31 & \dbarFPR{barGray}{0.98} \\
        & SCOPD+$^\dagger$ & 77.12 & 84.89 & 69.93 & 87.88 & 93.5 & 12.14 & & 83.31 & \dbar{barGray}{1.89} & 6.29 & \dbarFPR{barGray}{0.96} \\
        & LT-OPD$^\dagger$ & 76.64 & 84.21 & 70.14 & 87.84 & 93.2 & 9.74 & & 83.09 & \dbar{barGray}{1.67} & 6.09 & \dbarFPR{barGray}{0.76} \\
        \addlinespace[1.5pt]
        & VisionZip & \underline{77.60} & \textbf{91.17} & \underline{72.03} & 87.75 & \underline{96.0} & 9.69 & & 83.00 & \dbar{barGray}{1.58} & 6.18 & \dbarFPR{barGray}{0.84} \\
        & DivPrune & 67.36 & 84.09 & 68.45 & 87.82 & 89.9 & 10.21 & & 82.93 & \dbar{barGray}{1.51} & 5.93 & \dbarFPR{barGray}{0.60} \\
        & MAP & 73.96 & 85.45 & 70.56 & 87.57 & 92.8 & \underline{9.26} & & 81.80 & \dbar{barGray}{0.38} & 5.02 & \dbarFPR{barGray}{-0.31} \\
        \rowcolor{rowFR}
        \multirow{-9}{*}[1pt]{\rotatebox[origin=c]{90}{\footnotesize\textbf{Qwen3-VL-8B}}}
        & \textbf{ForeRoute} & \textbf{79.44} & \underline{91.14} & \textbf{73.50} & \textbf{88.18} & \textbf{97.1} & \textbf{9.25} & \cellcolor{white} & 83.62 & \dbarBot{barTeal}{2.20} & 6.04 & \dbarBotFPR{barCharcoal}{0.71} \\
        \cmidrule{1-8}\cmidrule{10-13}
        & \textcolor{black!55}{\textit{Dense (100\%)}} & \textcolor{black!55}{80.08} & \textcolor{black!55}{87.92} & \textcolor{black!55}{61.30} & \textcolor{black!55}{88.38} & \textcolor{black!55}{100.0} & \textcolor{black!55}{7.54} & & \textcolor{black!55}{82.38} & \dbarRef & \textcolor{black!55}{4.04} & \dbarRefFPR \\
        \addlinespace[1.5pt]
        & Undistilled & 73.80 & 76.57 & 59.83 & 86.62 & 93.7 & 8.22 & & 78.76 & \dbarTop{barGray}{0.00} & 3.09 & \dbarTopFPR{barGray}{0.00} \\
        & SCOPD$^\dagger$ & 75.24 & 78.83 & 60.36 & 86.79 & 95.1 & \textbf{7.73} & & 79.13 & \dbar{barGray}{0.38} & 3.22 & \dbarFPR{barGray}{0.13} \\
        & SCOPD+$^\dagger$ & 75.56 & 78.67 & 60.57 & 86.81 & 95.2 & 8.51 & & 79.18 & \dbar{barGray}{0.42} & 3.24 & \dbarFPR{barGray}{0.16} \\
        & LT-OPD$^\dagger$ & 75.56 & 78.37 & \underline{61.30} & 86.81 & 95.4 & 9.34 & & 79.02 & \dbar{barGray}{0.27} & 3.04 & \dbarFPR{barGray}{-0.04} \\
        \addlinespace[1.5pt]
        & VisionZip & \underline{77.28} & 82.30 & 60.99 & \underline{87.68} & \underline{97.2} & 9.63 & & 80.64 & \dbar{barGray}{1.89} & 3.31 & \dbarFPR{barGray}{0.22} \\
        & DivPrune & 63.04 & 72.46 & 57.41 & 86.93 & 88.3 & 8.81 & & 79.98 & \dbar{barGray}{1.22} & 4.02 & \dbarFPR{barGray}{0.93} \\
        & MAP & 74.64 & \underline{82.76} & 60.46 & 87.23 & 96.2 & 8.36 & & 80.58 & \dbar{barGray}{1.82} & 4.18 & \dbarFPR{barGray}{1.09} \\
        \rowcolor{rowFR}
        \multirow{-9}{*}[1pt]{\rotatebox[origin=c]{90}{\footnotesize\textbf{LLaVA-OV-7B}}}
        & \textbf{ForeRoute} & \textbf{78.64} & \textbf{85.55} & \textbf{61.41} & \textbf{88.13} & \textbf{98.8} & \underline{8.06} & \cellcolor{white} & 81.44 & \dbarBot{barTeal}{2.69} & 3.38 & \dbarBotFPR{barCharcoal}{0.29} \\
        \cmidrule[\heavyrulewidth]{1-8}\cmidrule[\heavyrulewidth]{10-13}
    \end{tabularx}
    \caption{\textbf{Main results at 35\% visual token retention.} Rel.\ averages the four VQA scores, each normalized to Dense (100\%). In the left panel, \textbf{bold} and \underline{underlining} mark the best and second-best compressed scores per backbone. Bars show changes from Undistilled in percentage points. $^\dagger$ marks LLMs fine-tuned with LoRA.}
\label{tab:main_results}
\end{table*}

\subsection{Parallel Visual Token Routing}
\label{subsec:fusion_merging}
\noindent\textbf{Saliency Fusion.}
Reading a bar chart may require axis labels that the question does not mention. We therefore complement the router scores $p$ with a question-independent saliency prior $s^{\mathrm{vis}}$. In the final vision encoder layer, we sum the attention each patch receives across heads and evenly spaced visual query positions, then map these scores to visual tokens. To put the two signals on a common scale, we combine their normalized ranks to obtain
\begin{equation}
    s_i = (1-\beta)\mathcal{R}_i(s^{\mathrm{vis}})
        + \beta\mathcal{R}_i(p),
\end{equation}
where $\mathcal{R}_i(\cdot)$ is the normalized rank of patch token $i$, ranging from 0 for the lowest score to 1 for the highest. The weight $\beta\in[0,1]$ controls the contribution of question relevance to the fused score.

\noindent\textbf{Parallel Token Selection.}
We reserve slots within the $K$-token budget for any required layout delimiters, such as row separators in a visual grid. We fill the remaining slots with the highest-scoring patch tokens, which we call \emph{anchors}. Selecting one anchor leaves the scores of all other tokens unchanged, so we can select the entire set in parallel.

\noindent\textbf{Local Merging.}
To retain local detail within the same budget, we allow each unselected patch token $i$ to contribute to at most one anchor on the same grid. Among nearby anchors, we choose the anchor $j$ that maximizes $\rho_{ij}(1+\cos(v_i,v_j))$, where $v_i$ and $v_j$ are the token embeddings and $\rho_{ij}$ is a Gaussian weight that decays with distance on the patch grid.

We accept a match only if $\cos(v_i,v_j)\geq\tau_{\mathrm{sim}}$. Let $\mathcal{M}_j$ denote the set of tokens matched to anchor $j$. We update all anchor embeddings in parallel as
\begin{equation}
    \tilde{v}_j =
    \frac{v_j+\eta\sum_{i\in\mathcal{M}_j}\rho_{ij}v_i}
         {1+\eta\sum_{i\in\mathcal{M}_j}\rho_{ij}},
\end{equation}
where $\eta$ controls the weight of matched tokens. We leave unmatched anchors unchanged and preserve the original token order and position indices. Every decoder layer caches exactly $K$ visual tokens.

\section{Experiments}
\subsection{Experimental Setup}
\label{subsec:setup}
\noindent\textbf{Models and Benchmarks.}
We test ForeRoute on Qwen3-VL-4B/8B~\citep{bai2025qwen3} with dynamic-resolution encoding and LLaVA-OneVision-7B~\citep{li2025llavaonevision} with multi-crop AnyRes encoding. We evaluate reading on ChartQA~\citep{masry2022chartqa} and a held-out DocVQA~\citep{mathew2021docvqa} split (DocVQA-H). HallusionBench~\citep{guan2024hallusionbench} and POPE~\citep{li2023evaluating} probe hallucinations in VQA. We use \mbox{CHAIR-i}~\citep{rohrbach2018object} to measure object hallucinations in captions generated for 500 images from COCO~\citep{lin2014microsoft}.

For comparisons at matched visual KV budgets, we evaluate reading performance on ChartQA-H (200 questions) and DocVQA-P (500 questions), with latency measured on a fixed subset of 20 inputs from each split. Additional results on visual reasoning are reported in Appendix~\ref{app:ood_reasoning}.

\noindent\textbf{Baselines.}
Dense uses all visual tokens. We compare ForeRoute, VisionZip~\citep{yang2025visionzip}, DivPrune~\citep{alvar2025divprune}, and MAP~\citep{sun2026learning} at 35\% and 20\% retention with the LLM frozen. On both Qwen3-VL models, we also evaluate the in-LLM pruners FastV~\citep{chen2024image}, DART~\citep{wen2025stop}, Hi-Lo~\citep{sun2026hi}, and SparseVLM~\citep{zhang2025sparsevlm}, matching the total number of visual KV entries across layers (Section~\ref{subsec:efficiency} and Appendix~\ref{app:efficiency}).

At 35\% retention, we evaluate a static pruner alone (Undistilled) and with OPD. We adapt SCOPD and SCOPD+~\citep{jeddi2026scopd} to our common training protocol (Appendix~\ref{app:impl_baselines}). For both variants and LT-OPD~\citep{li2026fewer}, we train LoRA adapters with a full-view teacher on the same 16,129 examples as ForeRoute.

\noindent\textbf{Implementation Details.}
We train each router (1.38--1.62M parameters) for two epochs on 16,129 examples and reserve 1,351 for validation. Neither split shares images with the evaluation sets. Training on cached embeddings and teacher targets takes 8.6--31.6 minutes on a single RTX 4090 (48\,GiB). We estimate 95\% confidence intervals (CIs) from 10,000 paired bootstrap resamples clustered by image or document page (Appendix~\ref{app:impl}).

\begin{table*}[!t]
  \centering
  \small
  \providecolor{rowFR}{HTML}{EEF6F6}
  \providecolor{barTeal}{HTML}{0E6E73}
  \providecolor{barGray}{HTML}{A3B0BA}
  \providecolor{barAxis}{HTML}{94A2B0}
  \newcommand{\frRef}[1]{\textcolor{black!55}{#1}}
  \newcommand{\frBackbone}[1]{\multirow{-5}{*}[0.6pt]{\rotatebox[origin=c]{90}{\footnotesize\textbf{#1}}}}
  \newcommand{\frScale}{%
    \begin{tikzpicture}[baseline=0pt,x=21pt,y=1pt]
      \useasboundingbox (0.65,-1) rectangle (3.22,8.5);
      \draw[barAxis,line width=.45pt] (0.66,0) -- (3,0);
      \foreach \x in {1,2,3}{
        \draw[barAxis,line width=.45pt] (\x,0) -- (\x,1.9);
        \node[anchor=south,font=\tiny,text=black!70,inner sep=.35pt] at (\x,1.7) {\x$\times$};
      }
    \end{tikzpicture}}
  \newcommand{\frSpeed}[2]{%
    \begin{tikzpicture}[baseline=0pt,x=21pt,y=1pt]
      \useasboundingbox (0.65,0) rectangle (3.22,7);
      \draw[overlay,barAxis,line width=.5pt] (1,-4.15) -- (1,9.85);
      \ifdim #2pt=1pt\else
        \fill[#1,rounded corners=.65pt] (1,1.05) rectangle (#2,5.95);
      \fi
    \end{tikzpicture}}
  \newcommand{\frSpeedRef}{%
    \begin{tikzpicture}[baseline=0pt,x=21pt,y=1pt]
      \useasboundingbox (0.65,0) rectangle (3.22,7);
      \draw[overlay,barAxis,line width=.5pt] (1,-5.95) -- (1,9.70);
    \end{tikzpicture}}
  \setlength{\tabcolsep}{4.2pt}
  \renewcommand{\arraystretch}{1.16}
  \begin{tabularx}{\textwidth}{>{\cellcolor{white}}c@{\hspace{7pt}}>{\raggedright\arraybackslash}Xrrrrr>{\cellcolor{white}}p{1pt}rr@{\hspace{3.5pt}}l}
    \cmidrule[\heavyrulewidth]{1-7}\cmidrule[\heavyrulewidth]{9-11}
    & \multirow{2}{*}[-.4pt]{Method} & ChartQA & DocVQA-H & Hallusion & POPE & Rel. & & \multicolumn{3}{c}{DocVQA-P TTFT (RTX 4090)} \\
    & & Acc.$\uparrow$ & ANLS$\uparrow$ & Acc.$\uparrow$ & F1$\uparrow$ & (\%)$\uparrow$ & & P50 (ms)$\downarrow$ & Speedup$\uparrow$ & \frScale \\
    \cmidrule{1-7}\cmidrule{9-11}
    & \frRef{\textit{Dense (100\%)}} & \frRef{83.68} & \frRef{94.62} & \frRef{69.19} & \frRef{89.31} & \frRef{100.0} & & \frRef{239.0} & \frRef{1.00$\times$} & \frSpeedRef \\
    \addlinespace[1.8pt]
    & VisionZip & 45.88 & 54.96 & 60.46 & 82.11 & 73.1 & & 168.5 & 1.42$\times$ & \frSpeed{barGray}{1.42} \\
    & DivPrune & 45.44 & 66.84 & 64.04 & \textbf{86.97} & 78.7 & & \underline{144.7} & \underline{1.65$\times$} & \frSpeed{barGray}{1.65} \\
    & MAP & \underline{61.28} & \underline{78.34} & \textbf{66.04} & 84.66 & \underline{86.6} & & 172.4 & 1.39$\times$ & \frSpeed{barGray}{1.39} \\
    \rowcolor{rowFR}
    \frBackbone{Qwen3-VL-4B} & \textbf{ForeRoute} & \textbf{67.48} & \textbf{79.80} & \underline{65.62} & \underline{86.91} & \textbf{89.3} & & \textbf{142.1} & \textbf{1.68$\times$} & \frSpeed{barTeal}{1.68} \\
    \cmidrule{1-7}\cmidrule{9-11}
    & \frRef{\textit{Dense (100\%)}} & \frRef{85.08} & \frRef{95.02} & \frRef{73.92} & \frRef{88.44} & \frRef{100.0} & & \frRef{383.8} & \frRef{1.00$\times$} & \frSpeedRef \\
    \addlinespace[1.8pt]
    & VisionZip & 60.76 & 74.46 & 67.19 & 84.76 & 84.1 & & 241.6 & 1.59$\times$ & \frSpeed{barGray}{1.59} \\
    & DivPrune & 52.76 & 67.42 & 65.19 & \underline{86.51} & 79.7 & & \underline{216.4} & \underline{1.77$\times$} & \frSpeed{barGray}{1.77} \\
    & MAP & \underline{66.44} & \underline{78.27} & \underline{68.87} & 86.35 & \underline{87.8} & & 271.6 & 1.41$\times$ & \frSpeed{barGray}{1.41} \\
    \rowcolor{rowFR}
    \frBackbone{Qwen3-VL-8B} & \textbf{ForeRoute} & \textbf{72.44} & \textbf{84.09} & \textbf{71.40} & \textbf{87.10} & \textbf{92.2} & & \textbf{214.8} & \textbf{1.79$\times$} & \frSpeed{barTeal}{1.79} \\
    \cmidrule{1-7}\cmidrule{9-11}
    & \frRef{\textit{Dense (100\%)}} & \frRef{80.08} & \frRef{87.92} & \frRef{61.30} & \frRef{88.38} & \frRef{100.0} & & \frRef{975.2} & \frRef{1.00$\times$} & \frSpeedRef \\
    \addlinespace[1.8pt]
    & VisionZip & \underline{71.20} & 71.41 & \underline{60.36} & 86.18 & \underline{91.5} & & \textbf{350.0} & \textbf{2.79$\times$} & \frSpeed{barGray}{2.79} \\
    & DivPrune & 49.60 & 58.55 & 56.47 & 86.04 & 79.5 & & 363.1 & 2.69$\times$ & \frSpeed{barGray}{2.69} \\
    & MAP & 67.20 & \underline{75.06} & 59.10 & \underline{86.39} & 90.9 & & 1112.6 & 0.88$\times$ & \frSpeed{barGray}{0.88} \\
    \rowcolor{rowFR}
    \frBackbone{LLaVA-OV-7B} & \textbf{ForeRoute} & \textbf{76.08} & \textbf{81.86} & \textbf{61.09} & \textbf{87.14} & \textbf{96.6} & & \underline{351.0} & \underline{2.78$\times$} & \frSpeed{barTeal}{2.78} \\
    \cmidrule[\heavyrulewidth]{1-7}\cmidrule[\heavyrulewidth]{9-11}
  \end{tabularx}
    \caption{\textbf{Performance and latency at 20\% visual token retention without retraining.} Rel.\ and ranking conventions follow Table~\ref{tab:main_results}. Bars show speedups over Dense ($1\times$) based on median DocVQA-P TTFT.}
  \label{tab:tight_budget}
\end{table*}

\subsection{Main Results}
\label{subsec:main_results}
At 35\% retention, ForeRoute ranks first among compressed methods in 10 of 12 VQA evaluations and second in the other two (Table~\ref{tab:main_results}). Across the three backbones, it retains 96.5\%--98.8\% of Dense VQA performance (Rel.), exceeding the strongest baseline on each backbone by 1.15--2.92~pp.

\noindent\textbf{Fine-Grained Reading.}
With the LLM frozen, ForeRoute achieves the highest ChartQA accuracy among compressed methods and outperforms all three data-matched OPD baselines on both reading tasks. Across all three backbones, ForeRoute closes about 80\% of the ANLS gap between Undistilled and Dense on DocVQA-H. The strongest OPD baseline closes less than half of this gap.

\noindent\textbf{Object-Level Fidelity.}
All three OPD baselines improve both reading scores over Undistilled on every backbone. In seven of the nine comparisons, these gains coincide with increases in both POPE FPR and \mbox{CHAIR-i}. Among the compressed methods in Table~\ref{tab:main_results}, only ForeRoute achieves higher reading scores and lower \mbox{CHAIR-i} than Undistilled across all three backbones. It also achieves the highest POPE F1 on each backbone, with recall gains of 2.16--2.69~pp accompanied by FPR increases of 0.04--0.71~pp relative to Undistilled.

\begin{figure}[!t]
    \centering
    \includegraphics[width=\columnwidth]{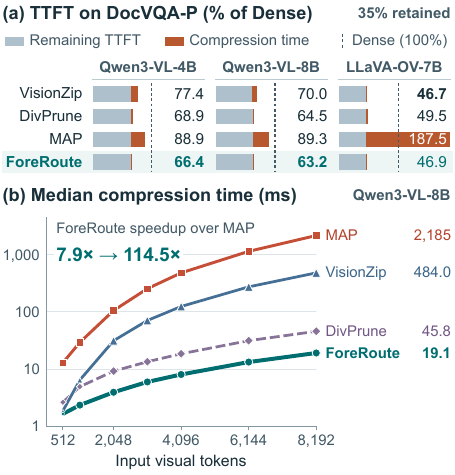}
    \caption{\textbf{Efficiency at 35\% retention.} (a)~Remaining TTFT is median TTFT minus median compression time. (b)~Compression time vs.\ input length (log $y$-axis).}
    \label{fig3:efficiency}
\end{figure}

\subsection{Tight-Budget Performance and Efficiency}
\label{subsec:efficiency}
\noindent\textbf{Tight-Budget Performance.}
As retention falls from 35\% to 20\%, ForeRoute shows the smallest decline among pre-LLM methods in five of six reading evaluations (Tables~\ref{tab:main_results} and~\ref{tab:tight_budget}). At 20\%, it ranks first in all six without retraining and preserves 89.3\%--96.6\% of Dense VQA performance.

\noindent\textbf{Time to First Token.}
At 35\% retention on DocVQA-P, compression time accounts for nearly all TTFT differences within each backbone (Figure~\ref{fig3:efficiency}(a)). On LLaVA-OneVision-7B, MAP's compression alone exceeds Dense's TTFT. ForeRoute reduces median TTFT by 53.1\% relative to Dense.

Among pre-LLM methods, ForeRoute ranks first or second in median TTFT in all 12 settings. At 20\% retention on LLaVA-OneVision-7B, speedups over Dense reach $2.78\times$ on DocVQA-P (Table~\ref{tab:tight_budget}) and $3.54\times$ on ChartQA-H. On the original inputs, median compression time stays below 12.9\,ms, including saliency extraction and routing.

\noindent\textbf{Compression Scalability.}
Figure~\ref{fig3:efficiency}(b) compares median compression times on Qwen3-VL-8B at 35\% retention using the same 20 DocVQA-P images. ForeRoute is fastest at all seven lengths. Its speedup over MAP grows from $7.9\times$ at 512 visual tokens to $114.5\times$ at 8,192, where compression takes 19.1\,ms for ForeRoute and 2,185\,ms for MAP.

\begin{table}[t]
\centering
\begingroup
\footnotesize
\setlength{\tabcolsep}{3pt}
\renewcommand{\arraystretch}{1.015}

\newcommand{\FRnum}{\dimexpr .135\columnwidth-2\tabcolsep\relax}
\newcommand{\FRname}{\dimexpr \columnwidth-4\dimexpr\FRnum\relax-10\tabcolsep-5pt\relax}
\newcommand{\FRshaded}{\rlap{\hspace*{-\tabcolsep}%
  \textcolor[RGB]{233,245,243}{\rule[-.37em]{\columnwidth}{1.25em}}}}
\newcommand{\FRsub}[1]{\hspace{.55em}#1}
\newcommand{\FRgroup}[1]{\multicolumn{5}{l}{\textit{#1}}}

\begin{tabular}{w{l}{\FRname}*{2}{w{c}{\FRnum}}!{\hspace{5pt}}*{2}{w{c}{\FRnum}}}
\toprule
\multicolumn{5}{c}{\textbf{(a) Answer-conditioned distillation}}\\
\addlinespace[1.8pt]
\multirow{2}{*}{Answer target}
 & \multicolumn{2}{c}{ChartQA}
 & \multicolumn{2}{c}{DocVQA-H}\\
\cmidrule(l{3pt}r{4pt}){2-3}
\cmidrule(l{4pt}r{3pt}){4-5}
 & 35\% & 20\% & 35\% & 20\%\\
\midrule
None (query only)
 & 75.44 & 63.00 & 88.50 & 74.29\\
Raw attention
 & 76.88 & 66.88 & 90.18 & 78.81\\
Shuffled (weighted)
 & 77.12 & 65.76 & 89.02 & 76.85\\
\FRshaded\textbf{Value-weighted}
 & 77.08 & 67.48 & 90.04 & 79.80\\
\midrule

\multicolumn{5}{c}{\textbf{(b) Inference components at 35\% retention}}\\
\addlinespace[1.8pt]
\multirow{2}{*}{Variant}
 & \multicolumn{2}{c}{ChartQA-H}
 & \multicolumn{2}{c}{DocVQA-H}\\
\cmidrule(l{3pt}r{4pt}){2-3}
\cmidrule(l{4pt}r{3pt}){4-5}
 & Acc. & $\Delta$ & ANLS & $\Delta$\\
\midrule
\FRshaded\textbf{ForeRoute} (ref.)
 & 76.50 & --- & 90.04 & ---\\

\addlinespace[2.6pt]
\FRgroup{Token scoring}\\
\FRsub{Encoder prior only}
 & 73.00 & \textminus3.50 & 84.98 & \textminus5.07\\
\FRsub{Query router only}
 & 74.50 & \textminus2.00 & 87.66 & \textminus2.38\\
\FRsub{Undistilled prior}
 & 74.50 & \textminus2.00 & 83.11 & \textminus6.93\\

\addlinespace[2.6pt]
\FRgroup{Token merging (fixed anchors)}\\
\FRsub{No merging}
 & 74.50 & \textminus2.00 & 89.55 & \textminus0.49\\
\FRsub{VisionZip merging}
 & 75.50 & \textminus1.00 & 89.34 & \textminus0.70\\
\bottomrule
\end{tabular}
\endgroup

\caption{\textbf{Qwen3-VL-4B ablations}. Shading marks ForeRoute. We compute $\Delta$ before rounding.}
\label{tab:ablation}
\end{table}

\begin{figure}[!t]
    \centering
    \includegraphics[width=\columnwidth]{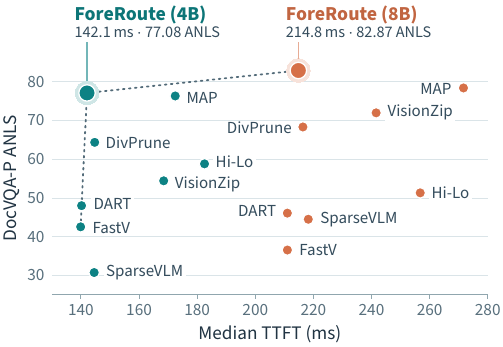}
    \caption{\textbf{DocVQA-P at a 20\% visual KV budget.} The dotted line traces the Pareto frontier across \mbox{Qwen3-VL-4B} (teal) and \mbox{Qwen3-VL-8B} (orange).}
    \label{fig:matched_kv}
\end{figure}

\noindent\textbf{Matched Visual KV Budgets.}
ForeRoute keeps $K$ visual tokens per layer without intermediate compaction. At 35\% and 20\% of Dense's total visual KV budget, it outperforms all in-LLM baselines on ChartQA-H and DocVQA-P across both Qwen3-VL models. Its lead over the best in-LLM baseline on DocVQA-P widens from 12.4 to 18.3 ANLS points on 4B and from 17.5 to 31.6 on 8B.

At 20\%, only ForeRoute appears on the Pareto frontier at both model sizes (Figure~\ref{fig:matched_kv}). On each backbone, FastV and DART save less than 4\,ms in median TTFT but score 29.1--46.3 ANLS points lower. ForeRoute on 4B outperforms six of seven compressed 8B baselines on both metrics.

\section{Ablation Study and Analysis}
\label{sec:analysis}
\subsection{Component Ablations}
\label{subsec:ablations}

\begin{table*}[!t]
  \centering
  \small
  \providecolor{rowFR}{HTML}{EEF6F6}
  \providecolor{qtTeal}{HTML}{0E6E73}
  \providecolor{qtAxisCol}{HTML}{9AABB6}
  \renewcommand{\arraystretch}{1.16}
  \setlength{\tabcolsep}{2.53pt}
  \newcommand{\qtScale}{%
    \begin{tikzpicture}[x=2.50pt,y=1pt,baseline=0pt]
      \useasboundingbox (-4,0) rectangle (16.5,8);
      \draw[qtAxisCol,line width=.45pt] (-4,-1.6) -- (15.5,-1.6);
      \foreach \p in {0,5,10,15}{
        \draw[qtAxisCol,line width=.45pt] (\p,-1.6) -- (\p,0);
        \node[anchor=base,inner sep=0pt,font=\scriptsize,text=black!70] at (\p,1.1) {$\p$};}
    \end{tikzpicture}}
  \newcommand{\qtRange}[4]{%
    \begin{tikzpicture}[x=2.50pt,y=1pt,baseline=0pt]
      \useasboundingbox (-4,0) rectangle (16.5,7);
      \draw[overlay,qtAxisCol,line width=.45pt] (0,-3.62) -- (0,10.4);
      \draw[#1,line width=.9pt] (#2,3.2) -- (#4,3.2);
      \draw[#1,line width=.65pt] (#2,1.5) -- (#2,4.9) (#4,1.5) -- (#4,4.9);
      \fill[#1] (#3,3.2) circle[radius=2.05pt];
    \end{tikzpicture}}
  \begin{tabularx}{\textwidth}{@{}Xcrrrr@{\,\textcolor{black!50}{/}\,}lrcr@{\,\textcolor{black!50}{/}\,}lrc@{}}
    \toprule
    \multirow{2}{*}[-2pt]{Benchmark} & \multirow{2}{*}[-2pt]{Budget} & \multicolumn{3}{c}{Score by routing input} & \multicolumn{4}{c}{All questions ($n{=}600$)} & \multicolumn{4}{c}{High-Div ($n{=}300$)} \\
    \cmidrule(lr){3-5}\cmidrule(lr){6-9}\cmidrule(lr){10-13}
    & & Prior only & Swapped & \textcolor{qtTeal}{Correct} & \multicolumn{2}{c}{W\,/\,L} & $\Delta$ & \qtScale & \multicolumn{2}{c}{W\,/\,L} & $\Delta$ & \qtScale \\
    \midrule
    \multirow{2}{*}{\shortstack[l]{DocVQA-H\\[-1pt]\textcolor{black!65}{(ANLS)}}} & 35\% & 85.41 & 87.89 & \cellcolor{rowFR}\textcolor{qtTeal}{91.03} & 54 & 8 & $+3.14$ & \qtRange{qtTeal}{1.86495}{3.13898}{4.50364} & 34 & 4 & $+3.62$ & \qtRange{qtTeal}{1.53803}{3.61531}{5.83091} \\
     & 20\% & 61.97 & 73.30 & \cellcolor{rowFR}\textcolor{qtTeal}{80.34} & 107 & 34 & $+7.04$ & \qtRange{qtTeal}{4.56607}{7.03898}{9.50978} & 66 & 19 & $+9.74$ & \qtRange{qtTeal}{6.14288}{9.74167}{13.45096} \\
    \midrule
    \multirow{2}{*}{\shortstack[l]{ChartQA-Human\\[-1pt]\textcolor{black!65}{(Acc.)}}} & 35\% & 61.00 & 63.33 & \cellcolor{rowFR}\textcolor{qtTeal}{64.33} & 24 & 18 & $+1.00$ & \qtRange{qtTeal}{-1.16667}{1.00000}{3.16667} & 13 & 7 & $+2.00$ & \qtRange{qtTeal}{-1.00000}{2.00000}{5.00000} \\
     & 20\% & 42.17 & 50.67 & \cellcolor{rowFR}\textcolor{qtTeal}{53.17} & 44 & 29 & $+2.50$ & \qtRange{qtTeal}{-0.33333}{2.50000}{5.33333} & 23 & 14 & $+3.00$ & \qtRange{qtTeal}{-1.00000}{3.00000}{7.00000} \\
    \bottomrule
  \end{tabularx}
    \caption{\textbf{Same-image question swaps with ForeRoute on Qwen3-VL-4B.} W/L and $\Delta$ report win/loss counts and mean gains for Correct over Swapped. Whiskers show paired 95\% bootstrap CIs clustered by image.}
  \label{tab:counterfactual}
\end{table*}

\noindent\textbf{Answer Supervision.}
Across all three backbones, answer supervision yields larger gains over query-only training on DocVQA-H at 20\% retention than at 35\%. On Qwen3-VL-4B, these gains more than double on both reading tasks (Table~\ref{tab:ablation}(a)). Most of the improvement persists without value weighting. At 20\% retention, shuffling the answers reduces the gains on both tasks but does not eliminate them.

\noindent\textbf{Evidence Recovery.}
On ChartQA-H, ForeRoute improves mean answer-region coverage over query-only routing. With merging disabled on Qwen3-VL-4B, we replace up to 5\% of the query-only router's selection with top-ranked tokens unique to ForeRoute. At both budgets, these swaps outperform the original selection and random swaps matched by saliency and location (Table~\ref{tab:evidence_controls}(b)). At 20\%, gains over random swaps reach 1.98~pp on ChartQA and 2.88 ANLS points on DocVQA-H.

\noindent\textbf{Inference Components.}
Combining query relevance with visual saliency outperforms either signal alone on both reading tasks at 35\% retention (Table~\ref{tab:ablation}(b)). On DocVQA-H, removing the router or the saliency prior reduces ANLS by 5.07 and 2.38 points, respectively. With anchors fixed, ANLS falls by 0.49 points without local merging.

\subsection{The Role of Query Conditioning}
\label{subsec:counterfactual}
For each of 300 held-out images per benchmark, we pair two questions with different answers (Table~\ref{tab:counterfactual}). With the LLM prompt and budget fixed, we select tokens using the target question (Correct), the other question (Swapped), or saliency alone (Prior only). High-Div denotes the 150 pairs per benchmark with the largest Jensen--Shannon divergence between the teacher's question-to-image attention maps.

Swapped outperforms Prior only on both benchmarks. On DocVQA-H, the advantage of Correct over Swapped more than doubles as retention falls from 35\% to 20\%. At 20\%, the gap reaches 7.04 ANLS points overall and 9.74 on High-Div pairs.

On ChartQA-Human, Swapped retains most of the gain over Prior only. Paired 95\% CIs for the difference between Correct and Swapped include zero at both budgets, even for High-Div pairs. Median attention divergence is about a quarter of that on DocVQA-H, suggesting that questions about the same chart may rely on similar visual evidence.

\begin{table}[t]
    \centering
    \small
    \setlength{\tabcolsep}{3.2pt}
    \renewcommand{\arraystretch}{1.02}
    \definecolor{frTint}{RGB}{233,245,243}
    \newcommand{\selAxis}{%
        \begin{tikzpicture}[x=3.85pt,y=1pt,baseline=0pt]
            \useasboundingbox (-6.9,0) rectangle (11.6,8);
            \draw[barAxis,line width=.4pt] (-5.4,-1.5) -- (10.4,-1.5);
            \foreach \x in {-5,0,5,10}{
                \draw[barAxis,line width=.4pt] (\x,-1.5) -- (\x,0);
                \node[anchor=base,inner sep=0pt,font=\scriptsize,text=black!70] at (\x,1.15) {$\x$};}
        \end{tikzpicture}}
    \newcommand{\selCI}[4]{%
        \begin{tikzpicture}[x=3.85pt,y=1pt,baseline=0pt]
            \useasboundingbox (-6.9,0) rectangle (11.6,7);
            \draw[overlay,barAxis,line width=.45pt] (0,-3.18) -- (0,8.94);
            \draw[#1,line width=.95pt] (#2,3.1) -- (#4,3.1);
            \draw[#1,line width=.7pt] (#2,1.25) -- (#2,4.95) (#4,1.25) -- (#4,4.95);
            \fill[#1] (#3,3.1) circle[radius=2.05pt];
        \end{tikzpicture}}
    \begin{tabularx}{\columnwidth}{Xcccc}
        \toprule
        \multirow{2}{*}[-2pt]{Scorer} & \multicolumn{2}{c}{Task score} & \multicolumn{2}{c}{Serial $-$ Top-$K$ (95\% CI)} \\
        \cmidrule(lr){2-3}\cmidrule(lr){4-5}
        & Top-$K$ & Serial & $\Delta$ & \selAxis \\
        \midrule
        \multicolumn{5}{l}{\textit{ChartQA-Human (Acc.)}} \\
        MAP & 46.50 & 49.67 & $+3.17$ & \selCI{barCharcoal}{0.50000}{3.16667}{5.83333} \\
        \rowcolor{frTint}
        \textbf{ForeRoute} & 52.17 & 51.00 & $-1.17$ & \selCI{barTeal}{-4.00000}{-1.16667}{1.66667} \\
        \addlinespace[2pt]
        \multicolumn{5}{l}{\textit{DocVQA-H (ANLS)}} \\
        MAP & 73.69 & 80.35 & $+6.67$ & \selCI{barCharcoal}{4.09853}{6.66534}{9.30735} \\
        \rowcolor{frTint}
        \textbf{ForeRoute} & 79.15 & 80.67 & $+1.52$ & \selCI{barTeal}{-1.20207}{1.52378}{4.37452} \\
        \bottomrule
    \end{tabularx}
    \caption{\textbf{Token selection on Qwen3-VL-4B.} At 20\% retention, we disable local merging and bootstrap \mbox{unrounded} paired differences by image.}
    \label{tab:scoring_selection}
\end{table}

\subsection{Scoring vs. Sequential Selection}
\label{subsec:tight_attribution}
We evaluate the MAP and ForeRoute scorers with both parallel top-$K$ and MAP's sequential Gram--Schmidt procedure. We use the same 600 questions per benchmark as in Table~\ref{tab:counterfactual}, with retention fixed at 20\% and local merging disabled.

ForeRoute outperforms MAP on both tasks with parallel top-$K$ (Table~\ref{tab:scoring_selection}). In a post hoc paired analysis, sequential selection narrows ForeRoute's lead by 4.33~pp on ChartQA-Human and 5.14 ANLS points on DocVQA-H. Only MAP benefits on both tasks, suggesting that ForeRoute relies less on iterative rescoring to identify informative tokens.

\section{Conclusion}
\label{sec:conclusion}
We find that the loss of visual evidence is a major bottleneck in fine-grained reading under visual token pruning. With the backbone frozen, \textbf{ForeRoute} transfers full-view teacher supervision to a lightweight pre-LLM router through answer-conditioned attention distillation. Across three MLLMs, ForeRoute outperforms other pre-LLM pruners in average VQA performance and surpasses data-matched output distillation on chart and document reading while preserving object-level fidelity. Its parallel routing enables TTFT speedups of up to $3.54\times$ without retraining across budgets. Our results highlight the value of using reference answers during training to guide visual evidence selection before the LLM begins reasoning.

\section*{Limitations}
ForeRoute uses teacher attention as a proxy for visual relevance. Details that receive little attention may still be essential to the answer. Because ForeRoute selects and merges tokens once before prefill, the LLM cannot retrieve discarded tokens during generation. This may hinder multi-step reasoning when an intermediate result determines which region of the image to inspect next.

Although the same router supports both token budgets, we extract attention maps offline and train a separate router for each backbone. We have not evaluated ForeRoute on multi-image or video tasks. We measure TTFT on a single RTX 4090 using 20 fixed inputs from each of two benchmarks, ChartQA-H and DocVQA-P. Speedups may vary with input resolution and GPU architecture.

\section*{Acknowledgments}
This work was supported in part by the National Natural Science Foundation of China (No. 62576176), in part by the Tianjin Science and Technology Major Project (No. 25ZXRGGX00120), and in part by the Fundamental Research Funds for the Central Universities (Nankai University, No. 070-63263245). The computational resources were supported by the Supercomputing Center of Nankai University (NKSC).
We used OpenAI Codex to assist with coding, experimental evaluation, and manuscript refinement.

\bibliography{reference}

@String(EMNLP         = {Proceedings of the Conference on Empirical Methods in Natural Language Processing})

@String(NAACL         = {Proceedings of the Conference of the North American Chapter of the Association for Computational Linguistics: Human Language Technologies})

@String(FindingsACL   = {Findings of the Association for Computational Linguistics: ACL})

@String(NeurIPS = {Advances in Neural Information Processing Systems})

@String(NIPS    = {Advances in Neural Information Processing Systems})

@String(ICLR    = {International Conference on Learning Representations})

@String(ICML    = {Proceedings of the International Conference on Machine Learning})

@String(TMLR    = {Transactions on Machine Learning Research})

@String(CVPR    = {Proceedings of the IEEE/CVF Conference on Computer Vision and Pattern Recognition})

@String(ICCV    = {Proceedings of the IEEE/CVF International Conference on Computer Vision})

@String(ECCV    = {Proceedings of the European Conference on Computer Vision})

@String(WACV    = {Proceedings of the IEEE/CVF Winter Conference on Applications of Computer Vision})

@article{bai2025qwen3,
  title={Qwen3-{VL} Technical Report},
  author={Bai, Shuai and Cai, Yuxuan and Chen, Ruizhe and Chen, Keqin and Chen, Xionghui and Cheng, Zesen and Deng, Lianghao and Ding, Wei and Gao, Chang and Ge, Chunjiang and others},
  journal={arXiv preprint arXiv:2511.21631},
  year={2025}
}

@article{li2025llavaonevision,
  title={{LLaVA-OneVision}: Easy Visual Task Transfer},
  author={Li, Bo and Zhang, Yuanhan and Guo, Dong and Zhang, Renrui and Li, Feng and Zhang, Hao and Zhang, Kaichen and Zhang, Peiyuan and Li, Yanwei and Liu, Ziwei and Li, Chunyuan},
  journal=TMLR,
  year={2025}
}

@inproceedings{chen2024image,
  title={An Image is Worth 1/2 Tokens After Layer 2: Plug-and-Play Inference Acceleration for Large Vision-Language Models},
  author={Chen, Liang and Zhao, Haozhe and Liu, Tianyu and Bai, Shuai and Lin, Junyang and Zhou, Chang and Chang, Baobao},
  booktitle=ECCV,
  pages={19--35},
  year={2024}
}

@inproceedings{yang2025visionzip,
  title={{VisionZip}: Longer is Better but Not Necessary in Vision Language Models},
  author={Yang, Senqiao and Chen, Yukang and Tian, Zhuotao and Wang, Chengyao and Li, Jingyao and Yu, Bei and Jia, Jiaya},
  booktitle=CVPR,
  pages={19792--19802},
  year={2025}
}

@inproceedings{alvar2025divprune,
  title={{DivPrune}: Diversity-Based Visual Token Pruning for Large Multimodal Models},
  author={Alvar, Saeed Ranjbar and Singh, Gursimran and Akbari, Mohammad and Zhang, Yong},
  booktitle=CVPR,
  pages={9392--9401},
  year={2025}
}

@inproceedings{masry2022chartqa,
  title={{ChartQA}: A Benchmark for Question Answering about Charts with Visual and Logical Reasoning},
  author={Masry, Ahmed and Long, Do Xuan and Tan, Jia Qing and Joty, Shafiq and Hoque, Enamul},
  booktitle=FindingsACL,
  pages={2263--2279},
  year={2022}
}

@inproceedings{mathew2021docvqa,
  title={{DocVQA}: A Dataset for {VQA} on Document Images},
  author={Mathew, Minesh and Karatzas, Dimosthenis and Jawahar, C. V.},
  booktitle=WACV,
  pages={2200--2209},
  year={2021}
}

@inproceedings{lu2024mathvista,
  title={{MathVista}: Evaluating Mathematical Reasoning of Foundation Models in Visual Contexts},
  author={Lu, Pan and Bansal, Hritik and Xia, Tony and Liu, Jiacheng and Li, Chunyuan and Hajishirzi, Hannaneh and Cheng, Hao and Chang, Kai-Wei and Galley, Michel and Gao, Jianfeng},
  booktitle=ICLR,
  year={2024}
}

@article{jeddi2026scopd,
  title={{SCOPD}: Sparse-Context On-Policy Self-Distillation for Efficient Vision-Language Models},
  author={Jeddi, Ahmadreza and Zhang, Enming and Gerigk, Jasper and Karaimer, Hakki and Azadani, Mozhgan Nasr and Luo, Jiayun and Le, Minh Ngoc and Aminian, Gholamali and Buurmeijer, Hugo and Chen, Yongchao and others},
  journal={arXiv preprint arXiv:2609.34044},
  year={2026}
}

@inproceedings{agarwal2024policy,
  title={On-Policy Distillation of Language Models: Learning from Self-Generated Mistakes},
  author={Agarwal, Rishabh and Vieillard, Nino and Zhou, Yongchao and Stanczyk, Piotr and Ramos Garea, Sabela and Geist, Matthieu and Bachem, Olivier},
  booktitle=ICLR,
  pages={21246--21263},
  year={2024}
}

@inproceedings{li2023evaluating,
  title={Evaluating Object Hallucination in Large Vision-Language Models},
  author={Li, Yifan and Du, Yifan and Zhou, Kun and Wang, Jinpeng and Zhao, Wayne Xin and Wen, Ji-Rong},
  booktitle=EMNLP,
  pages={292--305},
  year={2023}
}

@article{sun2026learning,
  title={Learning to Predict Middle-Layer Attention in {MLLMs} for Visual Token Pruning},
  author={Sun, Yuyao and Deng, Tao and Li, Shuang and Wang, Deqing and Geng, Hao and Yu, Minjun},
  journal={arXiv preprint arXiv:2608.06411},
  year={2026}
}

@inproceedings{zhang2025sparsevlm,
  title={{S}parse{VLM}: Visual Token Sparsification for Efficient Vision-Language Model Inference},
  author={Zhang, Yuan and Fan, Chun-Kai and Ma, Junpeng and Zheng, Wenzhao and Huang, Tao and Cheng, Kuan and Gudovskiy, Denis and Okuno, Tomoyuki and Nakata, Yohei and Keutzer, Kurt and Zhang, Shanghang},
  booktitle=ICML,
  pages={74840--74857},
  year={2025}
}

@inproceedings{zhang2025beyond,
  title={Beyond {A}ttention or {S}imilarity: {M}aximizing Conditional Diversity for Token Pruning in {MLLMs}},
  author={Zhang, Qizhe and Liu, Mengzhen and Li, Lichen and Lu, Ming and Zhang, Yuan and Pan, Junwen and She, Qi and Zhang, Shanghang},
  booktitle=NeurIPS,
  pages={25438--25468},
  year={2025}
}

@inproceedings{takezoe2026learnpruner,
  title={Learn{P}runer: {R}ethinking Attention-based Token Pruning in Vision Language Models},
  author={Takezoe, Rinyoichi and Li, Yaqian and Bo, Zi-Hao and Hou, Anzhou and Guang, Mo and Long, Kaiwen},
  booktitle=ICLR,
  pages={66381--66400},
  year={2026}
}

@inproceedings{wen2025efficient,
  title={Efficient Multi-modal Large Language Models via Progressive Consistency Distillation},
  author={Wen, Zichen and Wang, Shaobo and Zhou, Yufa and Zhang, Junyuan and Zhang, Qintong and Gao, Yifeng and Chen, Zhaorun and Wang, Bin and Li, Weijia and He, Conghui and others},
  booktitle=NIPS,
  pages={69726--69753},
  year={2025}
}

@inproceedings{gu2024minillm,
  title={{MiniLLM}: Knowledge Distillation of Large Language Models},
  author={Gu, Yuxian and Dong, Li and Wei, Furu and Huang, Minlie},
  booktitle=ICLR,
  pages={32694--32717},
  year={2024}
}

@article{zhang2026shortopd,
  title={Short{OPD}: {R}ecovering Pruned {LLMs} with Short-to-Long On-Policy Distillation},
  author={Zhang, Qingyu and Yuan, Qianhao and Lin, Hongyu and Lu, Yaojie and Han, Xianpei and Sun, Le and Li, Xiang and Xu, Ming and Li, Jiarui and Zhao, Xiuyin},
  journal={arXiv preprint arXiv:2607.13124},
  year={2026}
}

@article{yuan2026vision,
  title={Vision-{OPD}: Learning to See Fine Details for Multimodal {LLM}s via On-Policy Self-Distillation},
  author={Yuan, Qianhao and Lou, Jie and Yu, Xing and Lin, Hongyu and Sun, Le and Han, Xianpei and Lu, Yaojie},
  journal={arXiv preprint arXiv:2605.18740},
  year={2026}
}

@article{bi2026opd,
  title={{OPD-V}: Visual On-Policy Self-Distillation with Modality Balance},
  author={Aniri and Jinhe Bi and Peng Liao and Zengjie Jin and Volker Tresp and Fei Shen and Yunpu Ma and Tat-Seng Chua},
  journal={arXiv preprint arXiv:2608.05131},
  year={2026}
}

@article{zhang2026vad,
  title={{VAD}: Attributing Visual Evidence for Target Reconstruction in Multimodal On-Policy Distillation},
  author={Zhang, Kangning and Li, Yixing and Shao, Shuai and Li, Qingyao and Lu, Zhengxi and Yao, Zhiyuan and Lin, Jianghao and Jiao, Wenxiang and Lu, Yuan and Liu, Weiwen and others},
  journal={arXiv preprint arXiv:2607.28590},
  year={2026}
}

@inproceedings{chen2024we,
  title={Are We on the Right Way for Evaluating Large Vision-Language Models?},
  author={Chen, Lin and Li, Jinsong and Dong, Xiaoyi and Zhang, Pan and Zang, Yuhang and Chen, Zehui and Duan, Haodong and Wang, Jiaqi and Qiao, Yu and Lin, Dahua and others},
  booktitle=NIPS,
  pages={27056--27087},
  year={2024}
}

@article{xiao2024logicvista,
  title={Logic{V}ista: Multimodal {LLM} Logical Reasoning Benchmark in Visual Contexts},
  author={Xiao, Yijia and Sun, Edward and Liu, Tianyu and Wang, Wei},
  journal={arXiv preprint arXiv:2407.04973},
  year={2024}
}

@inproceedings{guan2024hallusionbench,
  title={{HallusionBench}: An Advanced Diagnostic Suite for Entangled Language Hallucination and Visual Illusion in Large Vision-Language Models},
  author={Guan, Tianrui and Liu, Fuxiao and Wu, Xiyang and Xian, Ruiqi and Li, Zongxia and Liu, Xiaoyu and Wang, Xijun and Chen, Lichang and Huang, Furong and Yacoob, Yaser and others},
  booktitle=CVPR,
  pages={14375--14385},
  year={2024}
}

@inproceedings{rohrbach2018object,
  title={Object Hallucination in Image Captioning},
  author={Rohrbach, Anna and Hendricks, Lisa Anne and Burns, Kaylee and Darrell, Trevor and Saenko, Kate},
  booktitle=EMNLP,
  pages={4035--4045},
  year={2018}
}

@inproceedings{sun2026hi,
    title     = {{Hi-Lo Prune}: Look at What You'll Lose before Pruning with Hierarchical Token Selection},
    author    = {Sun, Zixun and Dong, Yubo and Fan, Hehe and Yang, Yi},
    booktitle = CVPR,
    pages     = {31941--31951},
    year      = {2026}
}

@inproceedings{wen2025stop,
  title={Stop Looking for “Important Tokens” in Multimodal Language Models: Duplication Matters More},
  author={Wen, Zichen and Gao, Yifeng and Wang, Shaobo and Zhang, Junyuan and Zhang, Qintong and Li, Weijia and He, Conghui and Zhang, Linfeng},
  booktitle=EMNLP,
  pages={9961--9980},
  year={2025}
}

@article{li2026fewer,
  title={Fewer {T}okens, {M}ore {S}elf-{T}eaching: On-Policy Self-Distillation for Extreme Visual Token Reduction},
  author={Li, Junxian and Yang, Ruixuan and Zhang, Tianao and Xu, Tiange and Dong, Weisheng and Zhang, Yulun},
  journal={arXiv preprint arXiv:2609.32353},
  year={2026}
}

@article{li2026beyond,
  title={Beyond {I}solated {S}peedups: Agentic Co-Optimization for {VLM} Inference},
  author={Li, Xinqing and Zhang, Xu and Zhang, Xindong and Wu, Yu-Huan and Cheng, Ming-Ming and Zhang, Lei and Liu, Yun},
  journal={arXiv preprint arXiv:2612.16326},
  year={2026}
}

@article{zhang2026difit,
  title={Di{FiT}: {D}istribution-Fidelity-guided Visual Token Pruning for Multimodal Large Language Models},
  author={Zhang, Jingyuan and Niu, Nihao and Lv, Xinyang and Han, Beibei and Wang, Xiaoyun and Hou, Yanning and Xu, Ke},
  journal={arXiv preprint arXiv:2611.15069},
  year={2026}
}

@article{hu2026zoom,
  title={Zoom {W}here the {A}nswer {L}ooks: Cross-Resolution Self-Distillation for {MLLM}s under Visual-Token Budgets},
  author={Hu, Zhensheng and Xu, Guanglong and Hu, Guanqiang},
  journal={arXiv preprint arXiv:2610.32664},
  year={2026}
}

@inproceedings{gholami2027ansight,
  title     = {{Ansight}: Answer-Sensitive, Spatially Diverse Visual Token Pruning},
  author    = {Gholami, Peyman and Xiao, Robert and Sigal, Leonid},
  booktitle = ICLR,
  year      = {2027}
}

@inproceedings{xu2025llava,
  title={{LLaVA-CoT}: Let Vision Language Models Reason Step-By-Step},
  author={Xu, Guowei and Jin, Peng and Wu, Ziang and Li, Hao and Song, Yibing and Sun, Lichao and Yuan, Li},
  booktitle=ICCV,
  pages={2087--2098},
  year={2025}
}

@inproceedings{schwenk2022okvqa,
  title={{A-OKVQA}: A Benchmark for Visual Question Answering using World Knowledge},
  author={Schwenk, Dustin and Khandelwal, Apoorv and Clark, Christopher and Marino, Kenneth and Mottaghi, Roozbeh},
  booktitle=ECCV,
  pages={146--162},
  year={2022}
}

@inproceedings{lu2022learn,
  title={Learn to {E}xplain: Multimodal Reasoning via Thought Chains for Science Question Answering},
  author={Lu, Pan and Mishra, Swaroop and Xia, Tanglin and Qiu, Liang and Chang, Kai-Wei and Zhu, Song-Chun and Tafjord, Oyvind and Clark, Peter and Kalyan, Ashwin},
  booktitle=NIPS,
  pages={2507--2521},
  year={2022}
}

@inproceedings{lin2014microsoft,
  title={{Microsoft COCO}: Common Objects in Context},
  author={Lin, Tsung-Yi and Maire, Michael and Belongie, Serge and Hays, James and Perona, Pietro and Ramanan, Deva and Doll{\'a}r, Piotr and Zitnick, C Lawrence},
  booktitle=ECCV,
  pages={740--755},
  year={2014}
}

@inproceedings{zhang2025lmms,
  title={{LMMs-Eval}: Reality Check on the Evaluation of Large Multimodal Models},
  author={Zhang, Kaichen and Li, Bo and Zhang, Peiyuan and Pu, Fanyi and Cahyono, Joshua Adrian and Hu, Kairui and Liu, Shuai and Zhang, Yuanhan and Yang, Jingkang and Li, Chunyuan and Liu, Ziwei},
  booktitle={Findings of the Association for Computational Linguistics: NAACL 2025},
  pages={881--916},
  year={2025}
}

\clearpage
\appendix

\section{Implementation and Evaluation Details}
\label{app:impl}

\subsection{Router Implementation}
\label{app:impl_router}

\begin{table}[ht]
    \centering
    \small
    \setlength{\tabcolsep}{2.5pt}
    \begin{tabularx}{\columnwidth}{Xccc}
        \toprule
        \rowcolor{rowFR}
        \textbf{Backbone} & \multicolumn{2}{c}{\textbf{Qwen3-VL}} & \textbf{LLaVA-OV} \\
        \cmidrule(lr){2-3}\cmidrule(lr){4-4}
        Model size & 4B & 8B & 7B \\
        \midrule
        Teacher layers & \multicolumn{2}{c}{$\{12,14,16,18,20\}$} & $\{9,11,13,15,17\}$ \\
        Router width $d_{\mathrm{in}}$ & 256 & 192 & 192 \\
        Trainable params. & 1.38M & 1.62M & 1.43M \\
        Merge strength $\eta$ & 0.40 & 0.40 & 0.35 \\
        \bottomrule
    \end{tabularx}
    \caption{\textbf{ForeRoute settings by backbone.} We index the teacher's decoder layers from zero.}
    \label{tab:app_hyperparams}
\end{table}

The question and visual branches each apply RMSNorm, a bias-free projection to $d_{\mathrm{in}}$ dimensions, and a residual bottleneck with 64 hidden units and GELU activation. We scale the residual update by 0.25. The router uses $H=4$ heads of width $d_{\mathrm{in}}/H$ and a softmax temperature of $\tau=1$.

We aggregate attention across all heads in the five teacher layers listed in Table~\ref{tab:app_hyperparams}, using up to 32 evenly spaced question positions and all reference-answer positions. The default answer weight is $\lambda=0.30$ (Appendix~\ref{app:answer_supervision}). We train each router with AdamW for two epochs (4,034 updates) at a learning rate of $3\times10^{-4}$ with eight gradient accumulation steps. We use seed 42 for the main experiments.

At inference, we estimate saliency from up to 512 visual queries per grid or AnyRes crop and fix $\beta=0.35$ across backbones and budgets. For local merging, we consider anchors within $r_{\max}=2.5$ grid units of each unselected token. If none is in range, we consider only the nearest anchor on the same grid. We skip grids without anchors. Assignment and merging both use $\rho_{ij}=\exp(-d_{ij}^2/(2\sigma^2))$, where $d_{ij}$ is the Euclidean grid distance and $\sigma=1.5$. We merge a token only if its cosine similarity to the selected anchor is at least $\tau_{\mathrm{sim}}=0.25$.

\subsection{Datasets and Evaluation Protocols}
\label{app:impl_data}

We train all routers on the same 16,129 examples from LLaVA-CoT-Instruct-58K~\citep{xu2025llava}, A-OKVQA~\citep{schwenk2022okvqa}, ScienceQA~\citep{lu2022learn}, ChartQA~\citep{masry2022chartqa}, and DocVQA~\citep{mathew2021docvqa}. We reserve 1,351 additional examples for validation. Hashes of decoded RGB pixels show no exact matches between either split and the evaluation images.

\begin{table}[ht]
    \centering
    \small
    \setlength{\tabcolsep}{3pt}
    \begin{tabularx}{\columnwidth}{Xrrl}
        \toprule
        \rowcolor{rowFR}
        \textbf{Dataset} & \textbf{Items} & \textbf{Clusters} & \textbf{Use} \\
        \midrule
        ChartQA & 2,500 & 1,509 & Chart reading \\
        DocVQA-H & 2,104 & 585 & Document reading \\
        HallusionBench & 951 & 346 & Hallucination \\
        POPE & 9,000 & 500 & Object presence \\
        CHAIR & 500 & 500 & Captioning \\
        \midrule
        ChartQA-H & 200 & 188 & Diagnostics \\
        DocVQA-P & 500 & 409 & Efficiency \\
        ChartQA-Human & 600 & 300 & Paired questions \\
        DocVQA-H (paired) & 600 & 300 & Paired questions \\
        \bottomrule
    \end{tabularx}
    \caption{\textbf{Evaluation splits.} Clusters are images or pages. We use all three POPE splits. For CHAIR, we greedily decode one caption per COCO image.}
    \label{tab:eval_splits}
\end{table}

For query conditioning and token selection, we use the same question pairs with distinct answers per chart or page (Table~\ref{tab:eval_splits}). At matched visual KV budgets, we score all ChartQA-H and DocVQA-P questions and time 20 fixed inputs per split.

Unless noted, we resample images or pages with all their questions in 10,000 paired bootstrap draws, recomputing ratios from pooled counts per draw. The 95\% CIs span the 2.5th and 97.5th percentiles of unrounded paired differences.

We use PyTorch 2.13.0 and Transformers 5.17.0. With lmms-eval 0.7.4~\citep{zhang2025lmms}, we compute ChartQA relaxed accuracy at the default tolerance and extract MMStar answers (A--D).

\begin{table*}[t]
    \centering
    \small
    \renewcommand{\arraystretch}{1.04}
    \setlength{\tabcolsep}{6.0pt}
    \begin{tabularx}{\textwidth}{Xrrrrrr}
        \toprule
        Router & ChartQA $\Delta$ & DocVQA-H $\Delta$ & Hallusion $\Delta$ & POPE F1 $\Delta$ & POPE FPR $\Delta$ & CHAIR-i $\Delta$ \\
        \midrule
        VisionZip & $+$12.20$^*$ & $+$1.58$^*$ & $+$1.16 & $+$0.12 & $+$0.16 & $+$0.89 \\
        MAP & $+$7.72$^*$ & $+$0.82 & $-$0.42 & $-$0.18 & $+$0.56$^*$ & $+$1.38$^*$ \\
        \rowcolor{rowFR}
        \textbf{ForeRoute} & $+$11.24$^*$ & $+$1.52$^*$ & $+$1.05 & $+$0.22 & $+$0.11 & $-$0.29 \\
        \bottomrule
    \end{tabularx}
    \caption{\textbf{Effect of layout token preservation on LLaVA-OneVision-7B at 35\% retention.} $\Delta$ denotes the paired score difference with versus without delimiter protection. $^*$ marks 95\% bootstrap CIs excluding zero.}
    \label{tab:ov7b_newline}
\end{table*}

\subsection{Baselines and Budget Matching}
\label{app:impl_baselines}
We follow the original selection rules for all three pre-LLM baselines. VisionZip~\citep{yang2025visionzip} retains high-attention tokens and merges the rest into contextual tokens. Our implementation uses all visual queries to estimate saliency, separately for each AnyRes crop. DivPrune~\citep{alvar2025divprune} applies greedy max--min selection to projected visual embeddings using cosine distance. MAP~\citep{sun2026learning} combines learned importance scores with sequential Gram--Schmidt orthogonalization.

For $N$ visual tokens and retention rate $r$, we set $K=\max(1,\operatorname{round}(rN))$. Pre-LLM methods retain $K$ tokens per layer, including layout delimiters. For in-LLM pruners, we match the total across $L$ decoder layers to $LK$ visual KV entries. We verify cache lengths after prefill in separate untimed runs.

We retain each OPD method's supervision strategy under a common protocol (Table~\ref{tab:main_results}). All three use the static pruner from Undistilled, which combines saliency and local contrast with spatial quotas and local merging. We train rank-16 LoRA adapters for one epoch on the same 16,129 examples used to train ForeRoute. We evaluate all three baselines at 35\% retention.

Following \citet{jeddi2026scopd}, we supervise all eligible response positions in SCOPD and the most budget-sensitive 10\% in SCOPD+. We measure sensitivity by the Jensen--Shannon divergence (JSD) between student predictions at 35\% and 40\% retention given the same prefix. To standardize training across OPD baselines, both variants use a frozen full-view teacher and JSD loss in place of the original moving-average teacher and forward KL loss. For LT-OPD~\citep{li2026fewer}, retention follows a cosine schedule from 70\% to 35\% over the first 80\% of updates and then remains fixed.

\noindent\textbf{Training Cost.}
At 35\% retention, training SCOPD, SCOPD+, and LT-OPD on the same 16,129 examples takes approximately 9.1--26.6, 10.1--27.1, and 12.9--76.9 hours per backbone, respectively. ForeRoute distills full-view teacher attention offline once per backbone, eliminating online rollouts. Feature caching takes 1.34--5.25 hours and answer-target extraction 0.36--1.64 cumulative worker-hours. Fitting the router on cached inputs takes only 8.6--31.6 minutes on a single RTX 4090. The same router supports 20\% and 35\% retention by adjusting $K$ at inference, avoiding budget-specific OPD runs.

\subsection{Preserving Layout Tokens in AnyRes}
\label{app:layout_tokens}
LLaVA-OneVision-7B inserts an \texttt{image\_newline} token at the end of each row in the AnyRes visual grid. We reserve slots for these delimiters within the $K$-token budget and exclude them from patch selection and merging. At 35\% retention, we compare each method with and without delimiter protection under the same visual KV budget.

Preserving layout tokens improves ChartQA accuracy by 7.72--12.20~pp across all three methods (Table~\ref{tab:ov7b_newline}). For ForeRoute, these tokens occupy only 3.27\% of the retained sequence on ChartQA yet improve accuracy by 11.24~pp. Gains on DocVQA-H are more modest. These results highlight the importance of preserving spatial structure when compressing multi-crop visual inputs for chart reading.

\section{Visual Reasoning Benchmarks}
\label{app:ood_reasoning}
To assess generalization beyond chart and document reading, we evaluate ForeRoute on three visual reasoning benchmarks using Qwen3-VL-4B at 35\% retention (Table~\ref{tab:extended_reading}). We use greedy decoding and count each unparseable response as an error.

We use short-answer prompts for 1,500 questions from MMStar~\citep{chen2024we} and chain-of-thought (CoT) prompts for 447 labeled questions from LogicVista~\citep{xiao2024logicvista}, with limits of 16 and 512 new tokens, respectively. On MathVista~\citep{lu2024mathvista}, we evaluate both strategies on the same 1,000 questions, allowing up to 64 new tokens for short answers and 512 for CoT.
\begin{table}[!ht]
    \centering
    \small
    \setlength{\tabcolsep}{2.1pt}
    \renewcommand{\arraystretch}{0.94}
    \setlength{\aboverulesep}{0.85pt}
    \setlength{\belowrulesep}{1.2pt}
    \setlength{\abovecaptionskip}{4pt}
    \begin{tabularx}{\columnwidth}{@{}Xcccc@{}}
        \toprule
        Accuracy & \multicolumn{2}{c}{Short answer} & \multicolumn{2}{c}{Chain of thought} \\
        \cmidrule(lr){2-3}\cmidrule(lr){4-5}
        (\%) $\uparrow$ & MMStar & MathVista & MathVista & LogicVista \\
        \midrule
        \textit{Dense} & 59.73 & 58.20 & 64.80 & 34.68 \\
        VisionZip & 50.93 & 49.30 & 43.00 & \underline{20.58} \\
        MAP & \underline{51.27} & \underline{50.30} & \underline{46.40} & 20.36 \\
        \rowcolor{rowFR}
        \textbf{ForeRoute} & \textbf{53.47} & \textbf{52.70} & \textbf{49.40} & \textbf{23.27} \\
        \bottomrule
    \end{tabularx}
    \caption{\textbf{Visual reasoning at 35\% retention.}}
    \label{tab:extended_reading}
\end{table}

ForeRoute achieves the highest accuracy among compressed methods in all four settings, outperforming the strongest pruning baseline by 2.2--3.0~pp. This advantage persists under both short-answer and CoT prompting, extending the gains observed on chart and document reading to broader visual reasoning tasks.

\section{Additional Efficiency Results}
\label{app:efficiency}

\subsection{Matched Visual KV Budgets}
\label{app:stage0_early}
\begin{table*}[!t]
    \centering
    \small
    \setlength{\tabcolsep}{5pt}
    \renewcommand{\arraystretch}{1.05}
    \begin{tabularx}{\textwidth}{X*{8}{>{\centering\arraybackslash}p{35pt}}}
        \toprule
        & \multicolumn{4}{c}{Qwen3-VL-4B} & \multicolumn{4}{c}{Qwen3-VL-8B} \\
        \cmidrule(lr){2-5}\cmidrule(lr){6-9}
        & \multicolumn{2}{c}{ChartQA-H} & \multicolumn{2}{c}{DocVQA-P} & \multicolumn{2}{c}{ChartQA-H} & \multicolumn{2}{c}{DocVQA-P} \\
        \cmidrule(lr){2-3}\cmidrule(lr){4-5}\cmidrule(lr){6-7}\cmidrule(lr){8-9}
        Method & 35\% & 20\% & 35\% & 20\% & 35\% & 20\% & 35\% & 20\% \\
        \midrule
        FastV & 52.00 & 30.00 & 69.23 & 42.52 & 47.00 & 23.50 & 65.33 & 36.54 \\
        DART & 59.00 & 36.00 & 73.13 & 47.99 & 56.50 & 34.50 & 71.81 & 46.06 \\
        Hi-Lo & 59.00 & 44.50 & 74.44 & 58.78 & 56.50 & 50.50 & 68.94 & 51.29 \\
        SparseVLM & 48.50 & 23.50 & 61.09 & 30.73 & 52.50 & 28.00 & 72.84 & 44.48 \\
        \rowcolor{rowFR}
        \textbf{ForeRoute} & 76.00 & 63.00 & 86.81 & 77.08 & 82.50 & 67.00 & 90.36 & 82.87 \\
        \bottomrule
    \end{tabularx}
    \caption{\textbf{Reading performance at matched visual KV budgets.} We report ChartQA-H accuracy (200 questions) and DocVQA-P ANLS (500 questions). Budgets are relative to Dense, summed over all decoder layers. We evaluate ChartQA-H separately here, while Table~\ref{tab:ablation}(b) uses ForeRoute predictions from the full ChartQA run.}
    \label{tab:matched_kv}
\end{table*}

FastV and DART retain all visual tokens in the first two decoder layers, while Hi-Lo does so in the first three. For these methods, we distribute the remaining visual KV budget evenly across subsequent layers, subject to integer rounding. For SparseVLM v1.5, we calibrate the pruning schedule on 30 held-out examples and adjust the final pruning stage to match the target budget.

Under a fixed total budget, retaining all visual tokens in early layers leaves fewer tokens available to later layers. ForeRoute instead maintains a uniform visual KV length throughout the decoder. Notably, on both Qwen3-VL models, ForeRoute at a 20\% budget outperforms every in-LLM baseline at 35\% on both ChartQA-H and DocVQA-P (Table~\ref{tab:matched_kv}).

\subsection{Saliency Sampling}
\label{app:runtime_batch}
\begin{table*}[!t]
    \centering
    \begin{minipage}[t]{0.48\textwidth}
    \vspace{0pt}
    \centering
    \small
    \setlength{\tabcolsep}{3pt}
    \renewcommand{\arraystretch}{1.04}
    \begin{tabularx}{\linewidth}{c>{\raggedright\arraybackslash}Xrrr}
        \toprule
        Queries & Method & Acc.$\uparrow$ & ANLS$\uparrow$ & TTFT$\downarrow$ \\
        \midrule
        \multicolumn{5}{l}{\textit{35\% retention}} \\
        \multirow{2}{*}{All} & VisionZip & 77.50 & 89.72 & 269.18 \\
                             & \textbf{ForeRoute} & 83.00 & 92.50 & 270.71 \\
        \multirow{2}{*}{512} & VisionZip & 71.00 & 83.48 & 241.99 \\
                             & \textbf{ForeRoute} & 82.50 & 90.36 & 243.09 \\
        \midrule
        \multicolumn{5}{l}{\textit{20\% retention}} \\
        \multirow{2}{*}{All} & VisionZip & 49.50 & 71.94 & 241.83 \\
                             & \textbf{ForeRoute} & 70.50 & 86.68 & 242.20 \\
        \multirow{2}{*}{512} & VisionZip & 49.00 & 66.93 & 214.01 \\
                             & \textbf{ForeRoute} & 67.00 & 82.87 & 215.20 \\
        \bottomrule
    \end{tabularx}
    \caption{\textbf{Effect of saliency sampling on Qwen3-VL-8B.} We report ChartQA-H accuracy, DocVQA-P ANLS, and median TTFT (ms) on DocVQA-P.}
    \label{tab:saliency_sampling}
    \end{minipage}\hfill
    \begin{minipage}[t]{0.48\textwidth}
    \vspace{0pt}
    \centering
    \small
    \setlength{\tabcolsep}{3pt}
    \renewcommand{\arraystretch}{1.088}
    \begin{tabular*}{\linewidth}{@{\extracolsep{\fill}}lrrr}
        \toprule
        \multirow{2}{*}{Backbone} & \textbf{ForeRoute} & \multicolumn{2}{c}{Speedup over} \\
        \cmidrule(lr){2-2}\cmidrule(lr){3-4}
        & Time (ms) & MAP & MAP-NoSync \\
        \midrule
        \multicolumn{4}{l}{\textit{35\% retention}} \\
        Qwen3-VL-4B & 15.65 & $71.72\times$  & $78.44\times$ \\
        Qwen3-VL-8B & 19.08 & $114.52\times$ & $113.13\times$ \\
        LLaVA-OV-7B &  9.37 & $189.73\times$ & $188.03\times$ \\
        \midrule
        \multicolumn{4}{l}{\textit{20\% retention}} \\
        Qwen3-VL-4B & 14.37 & $49.84\times$  & $48.75\times$ \\
        Qwen3-VL-8B & 17.13 & $72.96\times$  & $72.12\times$ \\
        LLaVA-OV-7B &  8.24 & $121.55\times$ & $120.42\times$ \\
        \bottomrule
    \end{tabular*}
    \caption{\textbf{Effect of synchronization in MAP.} Median ForeRoute compression time and speedups at 8,192 visual tokens (Qwen3-VL) and 8,073 (LLaVA-OV).}
    \label{tab:map_sync}
    \end{minipage}
\end{table*}

To isolate the effect of saliency sampling, we evaluate ForeRoute and VisionZip on Qwen3-VL-8B using either all visual queries or the same stratified sample of up to 512 queries (Table~\ref{tab:saliency_sampling}).

Sampling reduces median TTFT by 27--28\,ms for both methods at both budgets. ForeRoute incurs a smaller loss in DocVQA-P ANLS than VisionZip at each budget. With identical sampling, the two methods differ in median TTFT by less than 1.2\,ms, while ForeRoute leads VisionZip by 6.88 ANLS points at 35\% retention and 15.94 at 20\%.

\subsection{Effect of Synchronization}
\label{app:router_scaling}

To assess the impact of CPU--GPU synchronization on compression time, we remove per-step synchronization from MAP while retaining its sequential selection procedure (MAP-NoSync). The two implementations select identical visual tokens in all 1,160 checks. On Qwen3-VL-4B at 35\% retention with 8,192 visual tokens, MAP exits early when its orthogonal basis saturates, while MAP-NoSync runs all 2,867 steps. At each backbone's longest tested input length, ForeRoute achieves compression speedups of $48.75\times$--$188.03\times$ over MAP-NoSync across both budgets (Table~\ref{tab:map_sync}).

\subsection{Batched Prefill and KV Cache Usage}
\label{app:batched_prefill}

To assess whether ForeRoute's efficiency gains extend to batched inference, we evaluate both Qwen3-VL models at 35\% retention with batch sizes of 4 and 8. We measure TTFT from preprocessed inputs through first-token selection and compute KV cache usage across all 36 decoder layers, including padding. Across the tested configurations, ForeRoute reduces KV cache memory by 57.3\%--61.8\% and achieves median TTFT speedups of $1.63\times$--$1.79\times$ over Dense.

\section{Additional Analyses and Ablations}
\label{app:mechanism}

\subsection{Effects of Answer Supervision}
\label{app:answer_supervision}

\begin{table*}[!t]
  \centering\small
  \providecolor{barTeal}{HTML}{0E6E73}
  \providecolor{barCharcoal}{HTML}{5A6570}
  \newcommand{\frOpen}{\tikz[baseline=0pt]\draw[barCharcoal,line width=.95pt,fill=white] (0,3.25pt) circle (2.1pt);}
  \newcommand{\frSolid}{\tikz[baseline=0pt]\fill[barTeal] (0,3.25pt) circle (2.55pt);}
  \newcommand{\frScale}{%
    \begin{tikzpicture}[baseline=0pt,x=13.1pt,y=1pt]
      \useasboundingbox (-1,-1) rectangle (7,8);
      \foreach \v in {0,2,4,6}
        \node[anchor=base,font=\footnotesize,text=barCharcoal,inner sep=0pt] at (\v,0) {\v};
    \end{tikzpicture}}
  \newcommand{\frPair}[6]{%
    \begin{tikzpicture}[baseline=0pt,x=13.1pt,y=1pt]
      \useasboundingbox (-1,-7.5) rectangle (7,14);
      \foreach \v in {2,4,6}
        \draw[black!12,line width=.4pt] (\v,-7.5) -- (\v,14);
      \draw[barCharcoal!72,line width=.55pt] (0,-7.5) -- (0,14);
      \draw[barCharcoal,line width=1pt] (#1,7.2) -- (#3,7.2);
      \draw[barCharcoal,line width=.8pt] (#1,5.4) -- (#1,9) (#3,5.4) -- (#3,9);
      \draw[barCharcoal,fill=white,line width=.95pt] (#2,7.2) circle[radius=2.1pt];
      \draw[barTeal,line width=1.1pt] (#4,-.7) -- (#6,-.7);
      \draw[barTeal,line width=.8pt] (#4,-2.5) -- (#4,1.1) (#6,-2.5) -- (#6,1.1);
      \fill[barTeal] (#5,-.7) circle[radius=2.55pt];
    \end{tikzpicture}}
  \setlength{\tabcolsep}{2.6pt}
  \begin{tabular*}{\textwidth}{@{\extracolsep{\fill}}lrrc@{\hskip 15pt}rrc@{}}
    \toprule
    & \multicolumn{3}{c}{ChartQA (pp)} & \multicolumn{3}{c}{DocVQA-H (ANLS points)}\\
    \cmidrule(r){2-4}\cmidrule(l){5-7}
    Backbone & \frOpen\,\textcolor{barCharcoal}{35\%} & \frSolid\,\textcolor{barTeal}{20\%} & \frScale
             & \frOpen\,\textcolor{barCharcoal}{35\%} & \frSolid\,\textcolor{barTeal}{20\%} & \frScale\\
    \midrule
    Qwen3-VL-4B & \textcolor{barCharcoal}{+1.64} & \textcolor{barTeal}{+4.48} & \frPair{0.71827}{1.64000}{2.57121}{3.16253}{4.48000}{5.79827}
        & \textcolor{barCharcoal}{+1.54} & \textcolor{barTeal}{+5.51} & \frPair{0.79578}{1.54105}{2.29491}{4.19674}{5.51146}{6.87957} \\
    Qwen3-VL-8B & \textcolor{barCharcoal}{+1.04} & \textcolor{barTeal}{+0.72} & \frPair{0.20008}{1.04000}{1.85709}{-0.40145}{0.72000}{1.85784}
        & \textcolor{barCharcoal}{+0.49} & \textcolor{barTeal}{+2.99} & \frPair{-0.13949}{0.48694}{1.11838}{1.84238}{2.98949}{4.13296} \\
    LLaVA-OV-7B & \textcolor{barCharcoal}{+0.20} & \textcolor{barTeal}{+1.08} & \frPair{-0.39809}{0.20000}{0.80192}{0.32115}{1.08000}{1.84964}
        & \textcolor{barCharcoal}{+0.42} & \textcolor{barTeal}{+1.95} & \frPair{-0.12776}{0.41841}{0.97350}{1.05112}{1.95226}{2.89738} \\
    \bottomrule
  \end{tabular*}
  \caption{\textbf{Gains from answer supervision.} We compare ForeRoute ($\lambda=0.30$) with query-only training ($\lambda=0$) at 35\% and 20\% retention. Whiskers show paired 95\% bootstrap CIs by chart or document page.}
  \label{tab:answer_transfer}
\end{table*}

\noindent\textbf{Across Backbones and Budgets.}
Answer supervision improves reading performance over query-only training in all 12 comparisons across backbones, tasks, and retention budgets (Table~\ref{tab:answer_transfer}). It also makes document reading more robust to aggressive pruning. As retention decreases from 35\% to 20\%, answer supervision reduces the loss in DocVQA-H performance by 1.53--3.97 ANLS points. In a post hoc paired analysis, the 95\% CIs for this reduction lie entirely above zero for all three backbones on DocVQA-H and for Qwen3-VL-4B alone on ChartQA.

\begin{table*}[!t]
    \centering
    \small
    \setlength{\tabcolsep}{4pt}
    \renewcommand{\arraystretch}{1.02}
    \begin{tabularx}{\textwidth}{cc*{6}{>{\centering\arraybackslash}X}}
        \toprule
        & & \multicolumn{2}{c}{Reading} & \multicolumn{2}{c}{POPE} & \multicolumn{2}{c}{Captioning} \\
        \cmidrule(lr){3-4}\cmidrule(lr){5-6}\cmidrule(lr){7-8}
        Budget & $\lambda$ & ChartQA $\uparrow$ & DocVQA-H $\uparrow$ & F1 $\uparrow$ & Recall $\uparrow$ & CHAIR-i $\downarrow$ & Recall $\uparrow$ \\
        \midrule
        \multirow{5}{*}{35\%} & 0.00 & 75.44 & 88.50 & \textbf{88.90} & \textbf{83.89} & 9.78 & 73.53 \\
        \rowcolor{rowFR}
        \cellcolor{white} & 0.30 & 77.08 & \underline{90.04} & \underline{88.81} & \underline{83.80} & \textbf{8.90} & \textbf{73.91} \\
         & 0.50 & \underline{77.88} & 89.71 & 88.29 & 82.93 & 9.73 & \underline{73.60} \\
         & 0.70 & 77.72 & \textbf{90.42} & 88.35 & 82.73 & 10.18 & 73.03 \\
         & 1.00 & \textbf{78.08} & 89.89 & 87.78 & 81.73 & \underline{9.07} & 72.72 \\
        \midrule
        \multirow{5}{*}{20\%} & 0.00 & 63.00 & 74.29 & \textbf{87.12} & \textbf{80.78} & 9.88 & 66.60 \\
        \rowcolor{rowFR}
        \cellcolor{white} & 0.30 & 67.48 & 79.80 & \underline{86.91} & \underline{80.58} & \underline{9.11} & \textbf{68.24} \\
         & 0.50 & \textbf{68.68} & 79.66 & 86.79 & 79.96 & 9.13 & \underline{67.93} \\
         & 0.70 & 68.28 & \underline{80.75} & 85.88 & 78.02 & 9.17 & 67.67 \\
         & 1.00 & \underline{68.48} & \textbf{81.88} & 84.52 & 76.07 & \textbf{9.07} & 67.61 \\
        \bottomrule
    \end{tabularx}
    \caption{\textbf{Sensitivity to the answer weight on Qwen3-VL-4B.} Shading marks the default $\lambda=0.30$. Bold and underlining indicate the best and second-best scores at each retention rate.}
    \label{tab:answer_weight}
\end{table*}

\noindent\textbf{Sensitivity to the Answer Weight.}
The answer weight $\lambda$ mediates a trade-off between fine-grained reading and object recall (Table~\ref{tab:answer_weight}). On Qwen3-VL-4B, all nonzero weights improve both reading scores over query-only training, with much of the gain already attained at $\lambda=0.30$. Further increasing $\lambda$ yields task-dependent improvements in reading performance, while POPE recall declines monotonically at both budgets. Among the nonzero weights, $\lambda=0.30$ achieves the highest POPE F1 and caption object recall at both budgets.

We initially favored $\lambda=0.50$ based on the reading development sets and adopted $\lambda=0.30$ after examining POPE results to balance reading performance and object recall.

\subsection{Evidence Recovery on ChartQA-H}
\label{app:answer_regions}

\begin{table*}[!t]
  \centering\small
  \newcommand{\arOpen}{\tikz[baseline=0pt]\draw[barCharcoal,line width=.9pt,fill=white] (0,3.25pt) circle (1.95pt);}
  \newcommand{\arSolid}{\tikz[baseline=0pt]\fill[barTeal] (0,3.25pt) circle (2.4pt);}
  \newcommand{\arAxis}{%
    \begin{tikzpicture}[baseline=0pt,x=4.0pt,y=1pt]
      \useasboundingbox (-7,0) rectangle (11.5,8);
      \foreach \v in {-5,0,5,10}
        \node[anchor=base,font=\footnotesize,text=barCharcoal,inner sep=0pt] at (\v,0) {$\v$};
    \end{tikzpicture}}
  \newcommand{\arWhisker}[4]{%
    \begin{tikzpicture}[baseline=0pt,x=4.0pt,y=1pt]
      \ifnum#1=35\relax\colorlet{arInk}{barCharcoal}\else\colorlet{arInk}{barTeal}\fi
      \useasboundingbox (-7,-3.25) rectangle (11.5,9.75);
      \foreach \v in {-5,5,10}
        \draw[black!11,line width=.4pt] (\v,-3.25) -- (\v,9.75);
      \draw[barCharcoal!70,line width=.55pt] (0,-3.25) -- (0,9.75);
      \draw[arInk,line width=1pt] (#2,3.25) -- (#4,3.25);
      \draw[arInk,line width=.75pt] (#2,1.45) -- (#2,5.05) (#4,1.45) -- (#4,5.05);
      \ifnum#1=35\relax
        \draw[arInk,fill=white,line width=.9pt] (#3,3.25) circle[radius=1.85pt];
      \else
        \fill[arInk] (#3,3.25) circle[radius=2.20pt];
      \fi
    \end{tikzpicture}}
  \setlength{\tabcolsep}{2pt}
  \begin{tabular*}{\textwidth}{@{\extracolsep{\fill}}lcrcrcrc@{}}
    \toprule
    \multirow{2}{*}[-2pt]{Comparison} & \multirow{2}{*}[-2pt]{Budget} & \multicolumn{2}{c}{Area covered} & \multicolumn{2}{c}{Hit rate} & \multicolumn{2}{c}{Accuracy}\\
    \cmidrule(l{1pt}r{5pt}){3-4}\cmidrule(l{1pt}r{5pt}){5-6}\cmidrule(l{1pt}){7-8}
    & & \multicolumn{1}{c}{$\Delta$ (pp)} & \arAxis & \multicolumn{1}{c}{$\Delta$ (pp)} & \arAxis & \multicolumn{1}{c}{$\Delta$ (pp)} & \arAxis\\
    \midrule
    \multirow{2}{*}{ForeRoute $-$ Query} & \arOpen\,\textcolor{barCharcoal}{35\%}
        & \textcolor{barCharcoal}{$+1.98$} & \arWhisker{35}{0.83368}{1.97985}{3.23984}
        & \textcolor{barCharcoal}{$0.00$} & \arWhisker{35}{-1.47783}{0.00000}{1.49254}
        & \textcolor{barCharcoal}{$+1.00$} & \arWhisker{35}{-1.51515}{1.00000}{3.96040} \\
     & \arSolid\,\textcolor{barTeal}{20\%}
        & \textcolor{barTeal}{$+3.38$} & \arWhisker{20}{1.31308}{3.38077}{5.51914}
        & \textcolor{barTeal}{$+3.00$} & \arWhisker{20}{0.99490}{3.00000}{5.50000}
        & \textcolor{barTeal}{$+3.50$} & \arWhisker{20}{-2.50000}{3.50000}{9.45274} \\
    \addlinespace[2.5pt]
    \multirow{2}{*}{ForeRoute $-$ Raw} & \arOpen\,\textcolor{barCharcoal}{35\%}
        & \textcolor{barCharcoal}{$+0.02$} & \arWhisker{35}{-1.14876}{0.01844}{1.21738}
        & \textcolor{barCharcoal}{$+0.50$} & \arWhisker{35}{0.00000}{0.50000}{1.53846}
        & \textcolor{barCharcoal}{$+1.00$} & \arWhisker{35}{-0.98039}{1.00000}{3.04569} \\
     & \arSolid\,\textcolor{barTeal}{20\%}
        & \textcolor{barTeal}{$-0.08$} & \arWhisker{20}{-1.53891}{-0.07525}{1.52673}
        & \textcolor{barTeal}{$+0.50$} & \arWhisker{20}{-1.01010}{0.50000}{2.47525}
        & \textcolor{barTeal}{$-1.00$} & \arWhisker{20}{-5.91133}{-1.00000}{3.58974} \\
    \arrayrulecolor{barAxis}\specialrule{.35pt}{2.4pt}{2.4pt}\arrayrulecolor{black}
    \multirow{2}{*}{Raw $-$ Query} & \arOpen\,\textcolor{barCharcoal}{35\%}
        & \textcolor{barCharcoal}{$+1.96$} & \arWhisker{35}{0.55371}{1.96141}{3.42445}
        & \textcolor{barCharcoal}{$-0.50$} & \arWhisker{35}{-2.43902}{-0.50000}{1.01523}
        & \textcolor{barCharcoal}{$0.00$} & \arWhisker{35}{-3.48259}{0.00000}{3.46535} \\
     & \arSolid\,\textcolor{barTeal}{20\%}
        & \textcolor{barTeal}{$+3.46$} & \arWhisker{20}{1.53866}{3.45601}{5.40619}
        & \textcolor{barTeal}{$+2.50$} & \arWhisker{20}{0.00000}{2.50000}{5.05051}
        & \textcolor{barTeal}{$+4.50$} & \arWhisker{20}{-0.51282}{4.50000}{9.95025} \\
    \bottomrule
  \end{tabular*}
  \caption{\textbf{Answer-region coverage on ChartQA-H with Qwen3-VL-4B.} Query uses question attention alone. Raw and ForeRoute add unweighted and value-weighted answer attention, respectively ($\lambda=0.30$). We average box coverage over questions and count any overlap as a hit. Whiskers show paired 95\% bootstrap CIs by chart.}
  \label{tab:answer_regions}
\end{table*}

We use the same answer boxes as Oracle in Table~\ref{tab:diagnosis}(a) to test whether answer supervision helps preserve visual evidence during pruning. We identify answer regions on ChartQA-H through exact text matching or unique numerical matching.

\begin{figure*}[p]
    \centering
    \includegraphics[width=\textwidth]{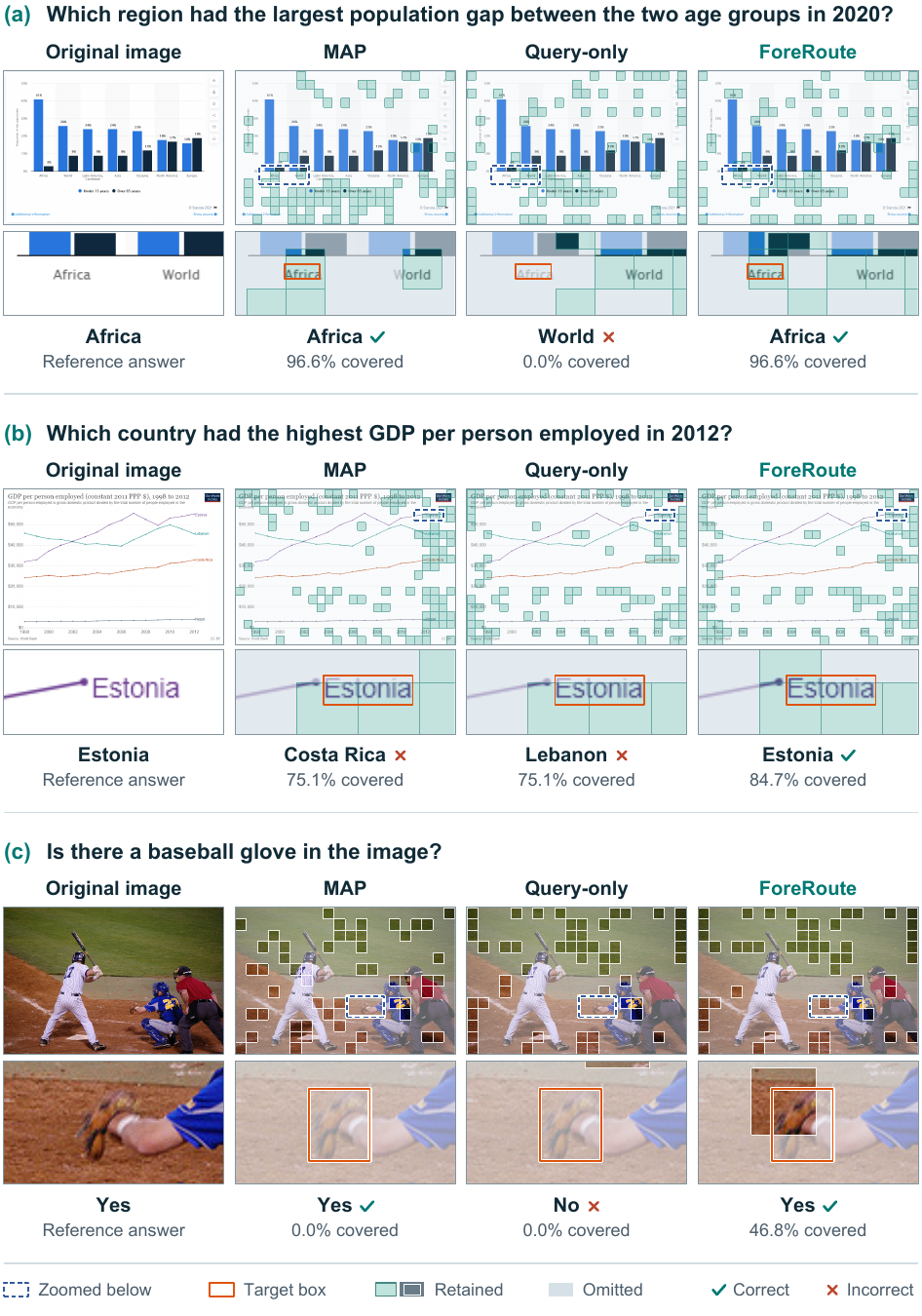}
    \caption{\textbf{Visual token selection at 20\% retention on Qwen3-VL-4B.} Blue dashed boxes mark the regions enlarged below. Teal shading on charts and white outlines on photos indicate retained tokens. Percentages show the fraction of each orange target box covered before merging. Some questions are shortened for display.}
    \label{fig:token_selection_cases}
\end{figure*}

\begin{figure*}[p]
    \centering
    \includegraphics[width=\textwidth]{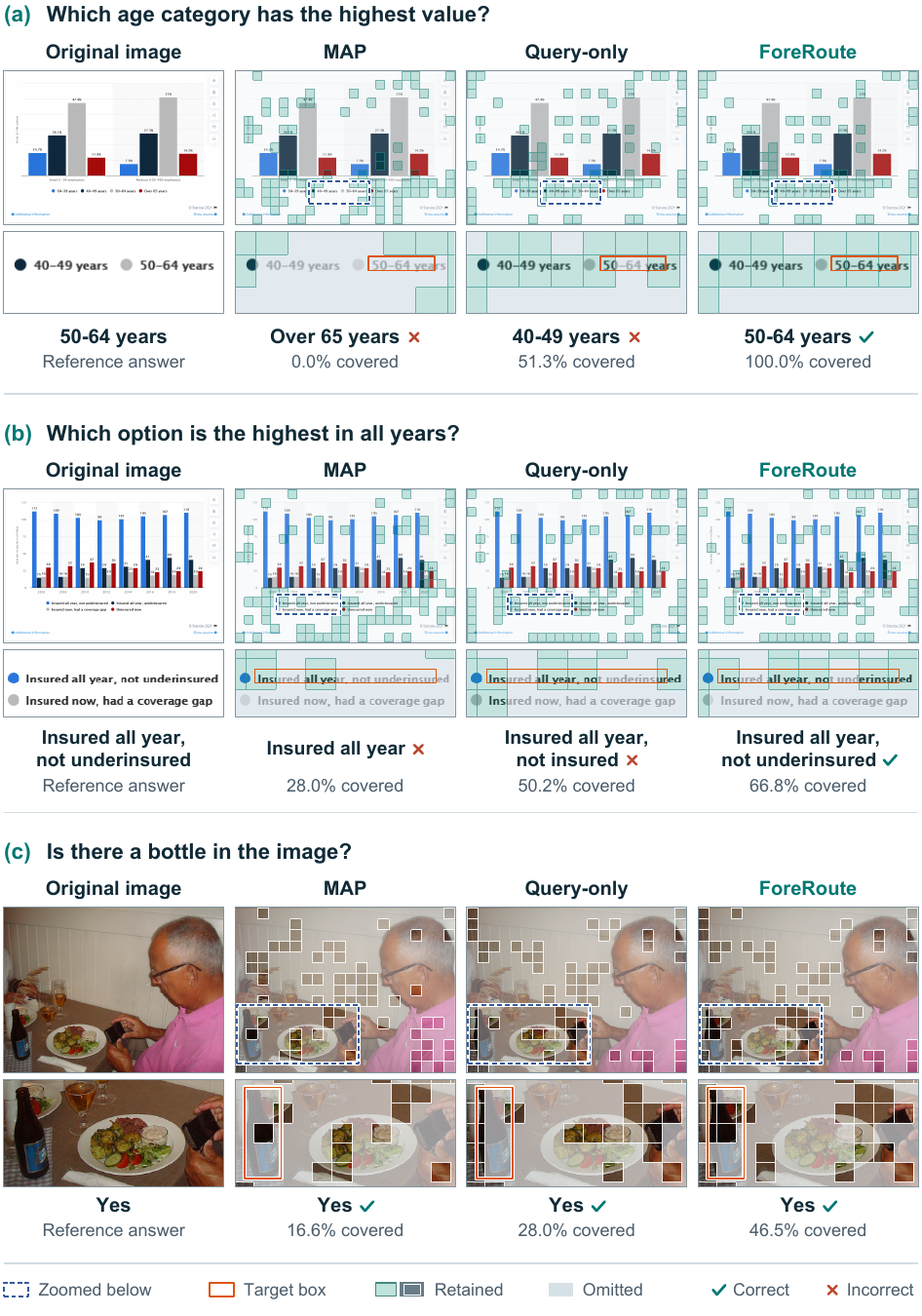}
    \caption{\textbf{Chart reading and object recognition at 20\% retention on Qwen3-VL-4B.} In (b), all three methods retain part of the target legend entry, yet only ForeRoute reproduces the qualifier \emph{not underinsured}. In (c), coverage refers to the larger bottle at the lower left.}
    \label{fig:token_selection_cases_additional}
\end{figure*}

\begin{figure*}[p]
    \centering
    \includegraphics[width=\textwidth]{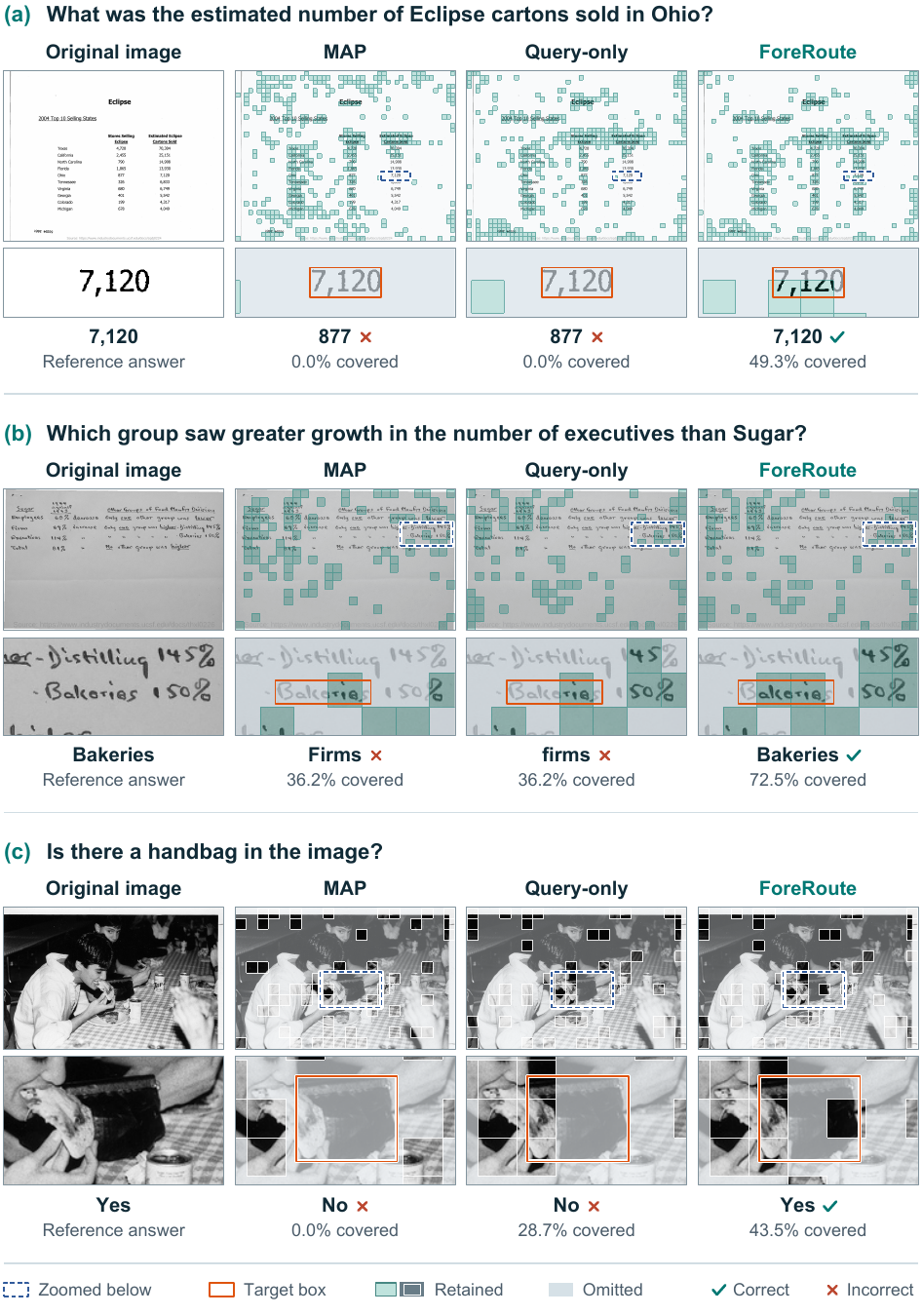}
    \caption{\textbf{Document reading and object recognition at 20\% retention on Qwen3-VL-4B.} In (a), both baselines report the number of stores (877) instead of the estimated number of cartons sold (7,120). We annotate the answer text in (a) and (b) for visualization and use the COCO object box in (c). The document questions are paraphrased.}
    \label{fig:token_selection_documents}
\end{figure*}

\noindent\textbf{Coverage Before Merging.}
We measure answer-box coverage after token selection (Table~\ref{tab:answer_regions}). At 35\% retention, ForeRoute and the query-only router both hit 97.5\% of the boxes, but ForeRoute increases mean coverage by 1.98~pp. At 20\%, the gain reaches 3.38~pp and the number of missed boxes falls from 23 to 17. Raw answer attention yields similar coverage gains. Figures~\ref{fig:token_selection_cases}--\ref{fig:token_selection_documents} illustrate coverage on charts, documents, and photographs.

\begin{table*}[!t]
  \centering\small
  \newcommand{\ecOpen}{\tikz[baseline=0pt]\draw[barCharcoal,line width=.9pt,fill=white] (0,3.25pt) circle (1.95pt);}
  \newcommand{\ecSolid}{\tikz[baseline=0pt]\fill[barTeal] (0,3.25pt) circle (2.35pt);}
  \newcommand{\ecAxis}{%
    \begin{tikzpicture}[baseline=0pt,x=11.8pt,y=1pt]
      \useasboundingbox (-.5,0) rectangle (4.23,8);
      \foreach \v in {0,2,4}
        \node[anchor=base,font=\footnotesize,text=barCharcoal,inner sep=0pt] at (\v,0) {$\v$};
    \end{tikzpicture}}
  \newcommand{\ecCI}[4]{%
    \begin{tikzpicture}[baseline=0pt,x=11.8pt,y=1pt]
      \ifnum#1=35\relax\colorlet{ecInk}{barCharcoal}\else\colorlet{ecInk}{barTeal}\fi
      \useasboundingbox (-.5,-3.3) rectangle (4.23,9.8);
      \foreach \v in {0,2,4}
         \draw[black!11,line width=.38pt] (\v,-3.3) -- (\v,9.8);
      \draw[barCharcoal!70,line width=.55pt] (0,-3.3) -- (0,9.8);
      \draw[ecInk,line width=1pt] (#2,3.25) -- (#4,3.25);
      \draw[ecInk,line width=.75pt] (#2,1.35) -- (#2,5.15) (#4,1.35) -- (#4,5.15);
      \ifnum#1=35\relax
        \draw[ecInk,fill=white,line width=.9pt] (#3,3.25) circle[radius=1.85pt];
      \else
        \fill[ecInk] (#3,3.25) circle[radius=2.30pt];
      \fi
    \end{tikzpicture}}

  \setlength{\tabcolsep}{1.8pt}
  \begin{tabular*}{\textwidth}{@{\extracolsep{\fill}}lcrrrrc@{\hskip 10pt}rrrrc@{}}
  \toprule
  \multirow{2}{*}[-2pt]{Task} & \multirow{2}{*}[-2pt]{Budget}
    & \multicolumn{5}{c}{\textbf{(a) Answer matching}\quad\textcolor{barCharcoal}{With merging}}
    & \multicolumn{5}{c}{\textbf{(b) Token replacement}\quad\textcolor{barCharcoal}{Without merging}}\\
  \cmidrule(l{1pt}r{6pt}){3-7}\cmidrule(l{3pt}){8-12}
   & & Query & Shuffled & Correct & \multicolumn{1}{c}{$\Delta$} & \ecAxis
     & Query & Random & Guided & \multicolumn{1}{c}{$\Delta$} & \ecAxis \\
  \midrule
  \multirow{2}{*}{\shortstack[l]{ChartQA\\(Acc.)}} & \ecOpen\,\textcolor{barCharcoal}{35\%} & 75.63 & 76.95 & 77.21 & \textcolor{barCharcoal}{\textbf{+0.27}} & \ecCI{35}{-0.1875}{0.2667}{0.7223} & 74.84 & 75.23 & 76.76 & \textcolor{barCharcoal}{\textbf{+1.53}} & \ecCI{35}{0.7875}{1.528}{2.2579} \\
   & \ecSolid\,\textcolor{barTeal}{20\%} & 63.07 & 65.92 & 66.97 & \textcolor{barTeal}{\textbf{+1.05}} & \ecCI{20}{0.3591}{1.0533}{1.7608} & 61.92 & 61.86 & 63.84 & \textcolor{barTeal}{\textbf{+1.98}} & \ecCI{20}{1.0792}{1.976}{2.8895} \\
\arrayrulecolor{barAxis!65}\specialrule{.35pt}{1.8pt}{1.8pt}\arrayrulecolor{black}
  \multirow{2}{*}{\shortstack[l]{DocVQA-H\\(ANLS)}} & \ecOpen\,\textcolor{barCharcoal}{35\%} & 88.50 & 89.10 & 89.75 & \textcolor{barCharcoal}{\textbf{+0.65}} & \ecCI{35}{0.2679}{0.6504}{1.0352} & 87.73 & 88.03 & 89.15 & \textcolor{barCharcoal}{\textbf{+1.12}} & \ecCI{35}{0.4929}{1.1176}{1.7474} \\
   & \ecSolid\,\textcolor{barTeal}{20\%} & 74.82 & 77.08 & 78.59 & \textcolor{barTeal}{\textbf{+1.50}} & \ecCI{20}{0.7907}{1.5026}{2.2269} & 72.66 & 72.96 & 75.84 & \textcolor{barTeal}{\textbf{+2.88}} & \ecCI{20}{2.0161}{2.8811}{3.7363} \\
  \bottomrule
  \end{tabular*}
    \caption{\textbf{Answer supervision on Qwen3-VL-4B.} Query uses question attention alone. In (a), $\Delta$ is \mbox{Correct $-$ Shuffled} averaged over three training seeds. In (b), $\Delta$ is \mbox{Guided $-$ Random} with up to 5\% of retained tokens replaced (seed 42, five random draws). $\Delta$ uses unrounded scores. Whiskers show paired 95\% bootstrap CIs.}
  \label{tab:evidence_controls}
\end{table*}

\noindent\textbf{Diagnostic Protocol.}
For Table~\ref{tab:diagnosis}(a), we start from Undistilled at 35\% retention. For Pass@8, we draw eight responses per fixed input using top-$p$ sampling ($p=0.9$, temperature $0.7$). A question counts as solved if any response is correct.

Both replacement experiments use greedy decoding at fixed $K$. Oracle ranks cells overlapping the answer box by intersection area. Teacher targets the top $K$ tokens by full-view question-to-image attention across the layers in Table~\ref{tab:app_hyperparams}. We randomly remove retained tokens outside each target set. We restore the highest-ranked discarded targets. The control fills the same slots by sampling uniformly from discarded non-target tokens.

We target a replacement rate of 5\%, rounding $0.05K$ to the nearest integer for Oracle and down for Teacher. For each question, we match the replacement count between the intervention and its control, subject to candidate availability.

\subsection{Answer Matching and Token Swaps}
\label{app:evidence_controls}

\noindent\textbf{Answer Matching.}
We shuffle answers within each training dataset, matching answer type and token count. For each original image and question, we recompute the teacher's answer attention using the substituted answer. We fix $\lambda=0.30$, retain value weighting, and use the same permutation across seeds 42--44.

Training with shuffled answers yields higher mean scores than query-only training in all four settings (Table~\ref{tab:evidence_controls}(a)). Correct pairing provides a larger benefit at 20\% retention than at 35\%, adding 1.05~pp on ChartQA and 1.50 ANLS points on DocVQA-H at the tighter budget. It also increases mean answer-region coverage on ChartQA-H by 1.32~pp at 20\% retention.

\noindent\textbf{Token Swaps.}
With merging disabled, we replace up to 5\% of the query-only selection. We remove the lowest-ranked tokens absent from ForeRoute's selection and fill the same slots with either the highest-ranked tokens unique to ForeRoute or random tokens selected by neither router. We match replacement counts by image quadrant and saliency quartile. We retain all questions in the evaluation, including those with no feasible swap.

Guided swaps outperform matched random swaps in all four settings (Table~\ref{tab:evidence_controls}(b)). At 20\% retention, guided swaps raise DocVQA-H ANLS by 3.18 points over the original selection, compared with 0.30 for random swaps. They also improve mean answer-region coverage on ChartQA-H by 1.47~pp over the matched control.

\newpage
\noindent\textbf{Variation Across Training Seeds.}
Correct pairing improves on shuffled answers for every seed at both budgets on DocVQA-H, while the ranking varies across seeds on ChartQA. Relative to query-only training, ForeRoute improves reading scores in all 12 comparisons (Table~\ref{tab:seed_answer_gain}). On each task, the smallest gain across seeds at 20\% retention exceeds the largest gain at 35\%.

\begin{table}[t]
  \centering\small
  \newcommand{\seedHigh}{%
    \tikz[baseline=0pt]\draw[barCharcoal,fill=white,line width=.9pt] (0,3.25pt) circle (1.85pt);%
    \,\textcolor{barCharcoal}{35\%}}
  \newcommand{\seedLow}{%
    \tikz[baseline=0pt]\fill[barTeal] (0,3.25pt) circle (2.3pt);%
    \,\textcolor{barTeal}{20\%}}
  \setlength{\tabcolsep}{3.0pt}
  \renewcommand{\arraystretch}{1.10}
  \begin{tabular*}{\columnwidth}{@{\extracolsep{\fill}}ccccc@{}}
  \toprule
  \multirow{2}{*}[-2pt]{Seed} & \multicolumn{2}{c}{ChartQA (pp)} & \multicolumn{2}{c}{DocVQA-H (ANLS)}\\
  \cmidrule(l{3pt}r{4pt}){2-3}\cmidrule(l{4pt}){4-5}
    & \seedHigh & \seedLow & \seedHigh & \seedLow\\
  \midrule
  42 & \textcolor{barCharcoal}{+1.64} & \textcolor{barTeal}{+4.48} & \textcolor{barCharcoal}{+1.54} & \textcolor{barTeal}{+5.51} \\
  43 & \textcolor{barCharcoal}{+1.80} & \textcolor{barTeal}{+3.00} & \textcolor{barCharcoal}{+1.14} & \textcolor{barTeal}{+2.22} \\
  44 & \textcolor{barCharcoal}{+1.32} & \textcolor{barTeal}{+4.24} & \textcolor{barCharcoal}{+1.06} & \textcolor{barTeal}{+3.58} \\
  \arrayrulecolor{barAxis!70}\specialrule{.4pt}{1.6pt}{1.6pt}\arrayrulecolor{black}
  \textbf{Mean} & \textcolor{barCharcoal}{\textbf{+1.59}} & \textcolor{barTeal}{\textbf{+3.91}} & \textcolor{barCharcoal}{\textbf{+1.25}} & \textcolor{barTeal}{\textbf{+3.77}} \\
  \bottomrule
  \end{tabular*}
  \caption{\textbf{Answer supervision across training seeds.} We report ForeRoute's gains over query-only training on Qwen3-VL-4B, pairing runs by seed.}
  \label{tab:seed_answer_gain}
\end{table}

\begin{table}[!t]
    \centering
    \small
    \setlength{\tabcolsep}{3.9pt}
    \renewcommand{\arraystretch}{1.12}
    \begin{tabularx}{\columnwidth}{>{\centering\arraybackslash}Xcccc}
        \toprule
        \multirow{2}{*}{$\beta$}
        & \multicolumn{2}{c}{Reading}
        & \multicolumn{2}{c}{Captioning} \\
        \cmidrule(lr){2-3}\cmidrule(lr){4-5}
        & ChartQA$\uparrow$ & DocVQA-H$\uparrow$ & CHAIR-i$\downarrow$ & Recall$\uparrow$ \\
        \midrule
        0.00 & 72.96 & 84.92 & \underline{9.00} & \underline{73.98} \\
        0.25 & 76.28 & 89.22 & 9.71 & \textbf{74.23} \\
        \rowcolor{rowFR}
        \textbf{0.35} & \underline{77.04} & \textbf{89.95} & \textbf{8.90} & 73.91 \\
        0.45 & \textbf{78.48} & \underline{89.84} & 9.55 & 72.72 \\
        1.00 & 74.84 & 87.66 & 9.37 & 69.63 \\
        \bottomrule
    \end{tabularx}
    \caption{\textbf{Rank fusion on Qwen3-VL-4B.} We fix retention at 35\% and the seed at 42. Shading marks the default. Reading scores are from a rerun.}
    \label{tab:fusion_weight}
\end{table}

\subsection{Sensitivity to the Fusion Weight}
\label{app:fusion_weight}

We vary the weight $\beta$ assigned to query relevance at inference while keeping the trained router fixed. At 35\% retention, all three intermediate weights outperform either signal alone on both reading tasks (Table~\ref{tab:fusion_weight}). As $\beta$ increases from 0.25 to 0.45, ChartQA accuracy improves while object recall in captions declines. Our default $\beta=0.35$ achieves the highest DocVQA-H ANLS and the lowest \mbox{CHAIR-i}, with object recall within 0.32~pp of its peak. At 20\% retention, $\beta=0.45$ yields the highest scores on both reading tasks.

\subsection{Object Hallucinations after OPD}
\label{app:opd_audit}

In the distillation experiments in Table~\ref{tab:diagnosis}(b), we hold the student's retained visual tokens fixed. Among 4,500 negative POPE queries, SCOPD introduces 70 false positives relative to Undistilled and corrects none. Both SCOPD variants also yield higher \mbox{CHAIR-i} point estimates, though both paired 95\% CIs include zero.

To isolate the effect of the teacher's visual input, we give both teachers identical cues about the expected answer type and, when available, a short reasoning excerpt with the answer masked. We omit these cues for the student and both SCOPD variants. Compared with same-view supervision, full-view supervision improves POPE recall but introduces 69 additional false positives without correcting any. The increases in POPE recall, FPR, and \mbox{CHAIR-i} all have paired 95\% CIs above zero.

Full-view OPD also alters the student's generation behavior. On two images where both Undistilled and Same-view terminate normally, Full-view enters repetitive generation loops that persist until the 2,048-token limit. These two captions account for 52.2\% of its hallucinated object mentions. Even after excluding both images, the \mbox{CHAIR-i} gap remains positive at 1.36~pp (95\% CI $[0.51,2.21]$).

\subsection{Statistical Analysis of Main Results}
\label{app:bootstrap_ci}

\noindent\textbf{Pre-LLM Pruning.}
Across all three backbones and both retention budgets, ForeRoute achieves higher relative VQA performance than the strongest pre-LLM baseline in each setting (Tables~\ref{tab:main_results} and~\ref{tab:tight_budget}), with all six pointwise 95\% paired bootstrap CIs above zero. Against the strongest pre-LLM baseline per task, all six intervals also lie above zero on ChartQA, as do four of six on DocVQA-H. The two exceptions are VisionZip on Qwen3-VL-8B at 35\% retention and MAP on Qwen3-VL-4B at 20\%.

\noindent\textbf{Output Distillation.}
At 35\% retention, ForeRoute outperforms all three data-matched OPD baselines on both reading tasks across the three backbones. Gains span 2.32--3.48~pp on ChartQA and 6.24--10.09 ANLS points on DocVQA-H. All 18 pointwise 95\% paired bootstrap CIs lie above zero, supporting the effectiveness of distilling visual token selection for fine-grained reading.

\clearpage

\clearpage

\end{document}